\documentclass[lettersize,journal]{IEEEtran}
\usepackage{amsmath,amsfonts}
\usepackage{algorithmic}
\usepackage{algorithm}
\usepackage{array}
\usepackage[caption=false,font=normalsize,labelfont=sf,textfont=sf]{subfig}
\usepackage{textcomp}
\usepackage{stfloats}
\usepackage{url}
\usepackage{verbatim}
\usepackage{graphicx}
\usepackage{cite}
\usepackage[utf8]{inputenc}
\usepackage{graphicx}
\usepackage{algorithm}
\usepackage{algorithmic}
\usepackage[table]{xcolor}
\usepackage{amssymb}
\usepackage{booktabs}
\usepackage{multirow}
\usepackage{array}
\usepackage{subcaption}
\usepackage{enumitem}
\usepackage[misc]{ifsym} 
\usepackage{bbding}
\usepackage{makecell}
\usepackage{booktabs}   
\usepackage{colortbl}   
\usepackage{todonotes}
\usepackage{amsmath}
\usepackage[colorlinks, 
            linkcolor=blue, 
            anchorcolor=blue, 
            citecolor=blue, 
            urlcolor=blue]{hyperref}
\usepackage{tabularx}
\usepackage{amsmath}  

\begin{document}

\title{Point2RBox++: Revisiting Point-Supervised Oriented Object Detection}

\author{Xue~Yang,~\IEEEmembership{Member,~IEEE,}
        Teng~Zhang,
        Ziqian~Fan,
        Mingxin~Liu,
        Peiyuan~Zhang,
        Fengxiang~Wang,
        Yue~Zhou,~\IEEEmembership{Member,~IEEE},
        Yi~Yu,
        Zhihang~Zhong,~\IEEEmembership{Member,~IEEE},
        Zhirui~Wang,~\IEEEmembership{Member,~IEEE}, \\
        Tao~Fang,
        Yansheng~Li,~\IEEEmembership{Senior Member,~IEEE}
\thanks{Xue Yang, Teng Zhang, Mingxin Liu, Peiyuan Zhang, Tao Fang are with School of Automation and Intelligent Sensing, Shanghai Jiao Tong University, Shanghai, 200240, China (e-mail: yangxue-2019-sjtu@sjtu.edu.cn).}
\thanks{Ziqian Fan is with South China University of Technology, Guangdong, 510006, China.}
\thanks{Fengxiang Wang is with the School of Computer Science, National University of Defense Technology, Hunan, 410073, China.}
\thanks{Yi Yu is with School of Automation of Southeast University, Jiangsu, 210096, China.}
\thanks{Yue Zhou is with the School of GeoAI and Hindon STAI Institute, Key Laboratory of Geographic Information Science (Ministry of Education), East China Normal University, Shanghai, 200241, China.}
\thanks{Zhihang Zhong is with School of Artificial Intelligence, Shanghai Jiao Tong University, Shanghai, 200052, China.}
\thanks{Zhirui Wang is with the Aerospace Information Research Institute, Chinese Academy of Sciences, Beijing 100190, China, and also with the Key Laboratory of
Target Cognition and Application Technology (TCAT), Aerospace Information Research Institute, Chinese Academy of Sciences, Beijing, 100094, China.}
\thanks{Yansheng Li is with School of Remote Sensing and Information Engineering, Wuhan University, Wuhan 430079, China.}
\thanks{Corresponding author: Yi Yu (e-mail: yuyi@seu.edu.cn).}}

\markboth{Journal of \LaTeX\ Class Files,~Vol.~14, No.~8, August~2021}%
{Shell \MakeLowercase{\textit{et al.}}: A Sample Article Using IEEEtran.cls for IEEE Journals}


\maketitle

\begin{abstract}
Driven by the growing need for oriented object detection (OOD), learning from point annotations under a weakly-supervised framework has emerged as a promising alternative to costly and laborious manual labeling. However, due to the absence of angle and scale information inherent to point supervision, existing methods still underperform relative to fully supervised detectors by a substantial margin, which impedes their deployment in real-world applications. Through a thorough and systematic rethinking of point supervision, this paper addresses these challenges from multiple complementary perspectives. From a network architecture perspective, it resolves the label assignment issue arising from the incompatibility between point supervision and FPN layers. From a self-supervision standpoint, it learns angle and scale information without explicit supervisory signals. From a pseudo-labeling viewpoint, it establishes a comprehensive pipeline spanning construction, selection, and utilization, thereby formulating robust supervision tasks. Building upon these components, we present a series of point-supervised oriented object detection frameworks, namely Point2RBox-v2, Point2RBox-v3, and Point2RBox++, each of which progressively enhances the previous one. Collectively, these frameworks are both effective and robust, significantly narrowing the performance gap with fully supervised methods across diverse benchmark datasets.
\end{abstract}


\section{Introduction}

\begin{figure}[t]
    \centering
    \includegraphics[width=0.85\linewidth]{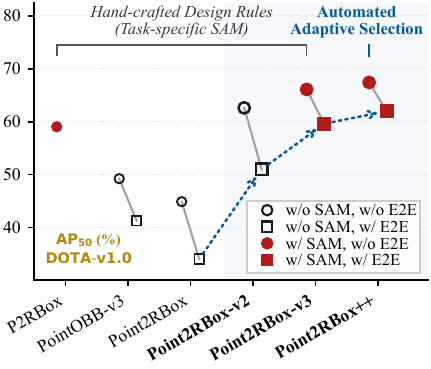}
    \caption{The evolutionary roadmap and paradigm evolution of point-supervised oriented object detection. It illustrates the milestones of our sequential works against prior arts across two distinct dimensions: SAM integration (colors) and end-to-end (E2E) training (marker shapes). Ours are highlighted in bold with shaded backgrounds. Notably, Point2RBox++ achieves further improvement without relying on task-specific hand-crafted selection rules during SAM integration, offering a cleaner and more effective solution.}
    \label{fig:teaser}
\end{figure}

\IEEEPARstart{O}{riented} object detection (OOD) has attracted growing attention due to the increasing demand for object direction estimation in diverse fields, including autonomous driving~\cite{feng2021deep}, aerial images~\cite{fu2020rotation, xia2018dota, yang2022arbitrary, yang2018automatic}, scene text~\cite{liao2018rotation, liu2018fots, zhou2017east}, retail~\cite{goldman2019precise, pan2020dynamic}, biomedical imaging~\cite{yu2026lv}, and industrial inspection~\cite{li2025pcbssd}. Compared with horizontal bounding boxes (HBoxes), oriented bounding boxes (RBoxes) provide more compact and accurate localization for rotated and elongated objects, especially in dense scenes where object overlap is severe. Despite the rapid progress of modern OOD frameworks, their performance still heavily depends on large amounts of high-quality annotations. However, annotating rotated boxes is substantially more labor-intensive and ambiguous than horizontal boxes, particularly under crowded layouts and unclear object boundaries. Previous studies show that annotating an RBox is 36.5\% more expensive than annotating an HBox. Moreover, compared with point annotations, the annotation cost increases by as much as 104.8\%~\cite{yu2025whollywood}. Such a significant annotation burden highlights the importance of weakly-supervised OOD.

Among various weak supervision paradigms, point supervision has emerged as an attractive solution due to its extremely low annotation cost and simple labeling procedure. Instead of requiring precise object boundaries or box vertices, point-supervised OOD only annotates object centers or representative points while still preserving coarse localization cues. Recent methods have demonstrated promising performance using point annotations~\cite{luo2024pointobb, ren2024pointobbv2, yu2024point2rbox, cao2023p2rbox, zhang2024pmho, liu2025pointsam, lu2025semantic}. Nevertheless, point annotations inherently lack explicit information about object extent, scale, and orientation, making reliable pseudo-label generation the central challenge of point-supervised OOD. Existing methods therefore attempt to recover object geometry from sparse points through handcrafted assumptions, heuristic priors, or external segmentation guidance.

A representative direction of point-supervised OOD derives pseudo masks from spatial layouts and inter-object relationships. Classical region partitioning techniques, such as Voronoi tessellation and watershed segmentation, naturally fit the point-supervised setting by separating neighboring instances according to spatial proximity and local image structures. Such strategies are particularly effective in high-density scenes, where surrounding objects provide strong geometric constraints on object boundaries. Building upon this observation, we introduce Point2RBox-v2~\cite{yu2024point2rbox} in CVPR 2025 conference, a layout learning paradigm that leverages Voronoi tessellation and watershed segmentation to generate pseudo masks from sparse point annotations. Instead of directly estimating object geometry from isolated points, the method learns object size and shape from the spatial arrangement of neighboring instances, where scene layout itself acts as an implicit supervisory signal. This layout-driven paradigm demonstrates strong performance in crowded scenes with densely distributed objects, where watershed-based separation naturally aligns with tightly packed object structures. However, when objects become sparsely distributed or spatial interactions weaken, the reliability of purely layout-based pseudo-mask generation deteriorates significantly.

Recently, the emergence of promptable foundation segmentation models has introduced a new perspective for weakly-supervised OOD. In particular, Segment Anything Model (SAM)~\cite{kirillov2023segment} demonstrates remarkable zero-shot segmentation capability using sparse prompts such as points. This development shifts the paradigm from traditional point-supervised learning, which infers object regions through geometric layout priors, toward point-prompted learning, which obtains object masks through large-scale semantic segmentation priors learned from massive data. Motivated by this capability, we propose Point2RBox-v3~\cite{zhang2025point2rbox} in ICLR 2026 conference. It combines watershed-based pseudo masks with SAM-generated masks within a unified framework. The key observation is that SAM performs well for isolated and visually separable objects, while watershed-based methods remain advantageous in crowded scenes with strong spatial interactions. This hybrid strategy demonstrates that point-supervised and point-prompted learning provide complementary strengths under different scene layouts. However, the selection between watershed and SAM still relies on manually designed heuristic rules, limiting the adaptability and generalization of the framework. Moreover, SAM itself often produces multiple candidate masks at different scales, introducing additional ambiguity in pseudo-mask selection.

These observations motivate us to revisit weakly-supervised OOD from a unified perspective that bridges point-supervised and point-prompted learning. Different pseudo-mask generation mechanisms capture complementary priors: watershed-based methods exploit spatial layout consistency, while SAM-based methods provide semantically meaningful object boundaries learned from large-scale data. Furthermore, different SAM mask scales correspond to different object granularities and contextual interpretations. Instead of relying on a single pseudo-mask generation strategy or handcrafted switching rules, a more principled framework should jointly consider multiple candidate pseudo masks and automatically determine the most reliable supervision target. This naturally motivates the proposed pseudo-mask gallery framework, which unifies diverse pseudo-mask generation strategies within a single adaptive learning paradigm.

The preliminary version of this article has partly appeared in recent conferences, including Point2RBox-v2 (CVPR 2025)~\cite{yu2025point2rbox} and Point2RBox-v3 (ICLR 2026)~\cite{zhang2025point2rbox}, where we explore the basic principles for point-supervised OOD, including layout learning and SAM-based pseudo label generation.
In this paper, we revisit point-supervised OOD from both network architecture and learning principles, and introduce Point2RBox++, an elegant framework that integrates various pseudo-label generation and utilization principles in a unified manner\footnotemark{}. The main contributions of this extended journal version are summarized as follows:
\textbf{1)} We quantitatively analyze the importance of the label assignment module in the point-supervised setting and unify the architectures of point supervision and fully supervision. \textbf{2)} To our best knowledge, this work is the
first attempt to learn point-supervised OOD from the layout
among objects, where we propose novel principles based on
Gaussian overlap and Voronoi tessellation. \textbf{3)} We design a complete pseudo-label generation and selection mechanism that exhibits strong complementarity and robustness. \textbf{4)} We extend our method to partial weakly-supervised tasks~\cite{liu2026pwood}. Furthermore, its architectural versatility is further validated across heterogeneous domains, including industrial PCB inspection and microscopic diatom analysis, demonstrating exceptional adaptability and scalability. \textbf{5)} The training pipeline and detailed implementation are elucidated. The source code will be made publicly available.

\footnotetext{This journal version significantly extends the preliminary conference versions, i.e. Point2RBox-v2 (CVPR 2025)~\cite{yu2025point2rbox} and Point2RBox-v3 (ICLR 2026)~\cite{zhang2025point2rbox}, especially in the following aspects: \textbf{1)} We reformulate the previous methods from a unified perspective and establish a more comprehensive point-supervised OOD framework (Sec.~\ref{subsec:frameworks}). \textbf{2)} We establish the theoretical upper bound for the label assignment module under the point-supervised setting (Sec.~\ref{subsec:upper_bound}). \textbf{3)} We address the reliance of Point2RBox-v3 on hand-crafted rules for selecting among SAM-generated candidate masks by introducing a min-match strategy, resulting in a simpler and more effective formulation while achieving comparable performance (Sec.~\ref{subsubsec:multi-pseudo-min-match}). \textbf{4)} Furthermore, we move beyond manual scenario-specific distinctions (e.g., sparse vs. dense distributions) by introducing a flexible pseudo-mask gallery framework. This framework unifies diverse pseudo-mask generation strategies and further improves performance when trained in an end-to-end fashion (Sec.~\ref{subsubsec:multi-pseudo-min-match}).
}

\section{Related Work}

\begin{figure*}[!htbp] 
  \centering
  \includegraphics[width=1\linewidth]{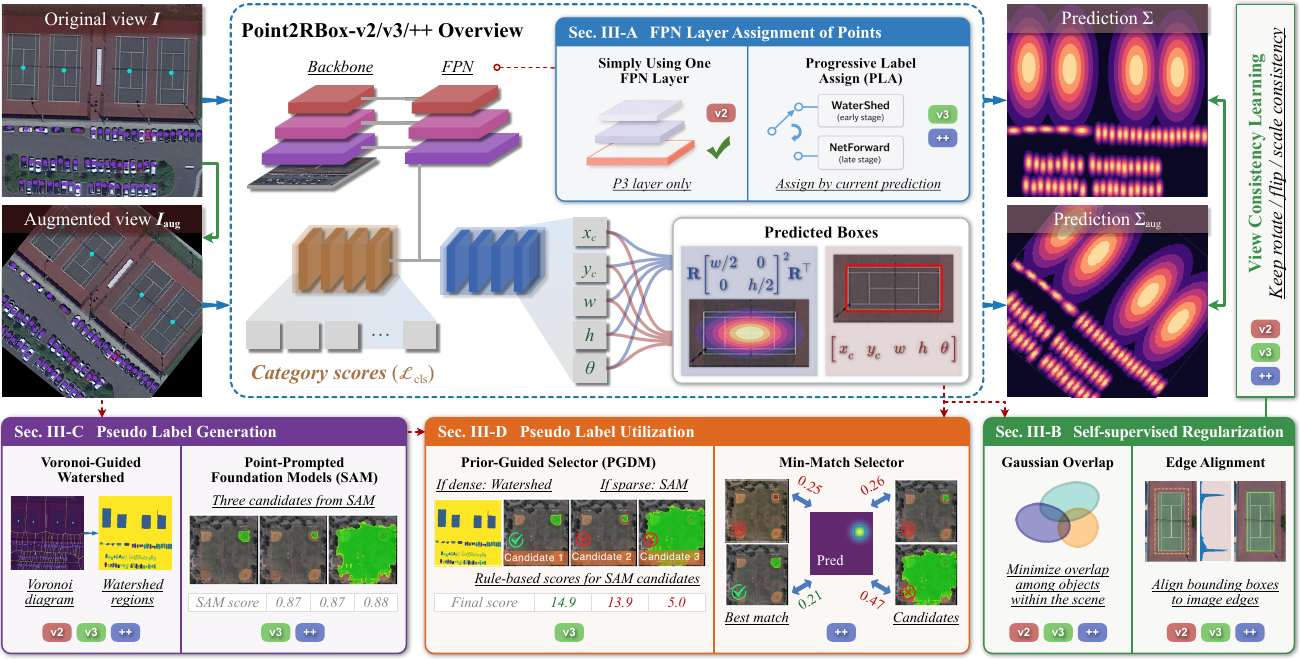}
  \caption{Overview of the Point2RBox-v2/v3/++ series from a unified perspective. We explores multiple key components of point-supervised oriented object detection, including FPN layer assignment (see~\ref{subsec:label_assignment}), self-supervised regularization (see~\ref{subsec:self_supervision}), pseudo label generation  (see~\ref{subsec:pseudo_label_generation}), and pseudo label utilization (see~\ref{subsec:pseudo_label_utilization}). Different versions progressively investigate and refine these modules within a consistent detector architecture. }
  \label{fig:arch}
\end{figure*}

\subsection{RBox-Supervised Oriented Detection}
In addition to horizontal detection~\cite{zhao2019object,liu2020deep}, oriented object detection (OOD)~\cite{yang2018automatic,wen2023comprehensive} has received extensive attention. Representative works include anchor-based detector Rotated RetinaNet~\cite{lin2017focal}, anchor-free detector Rotated FCOS~\cite{tian2019fcos}, and two-stage solutions, e.g. RoI Transformer~\cite{ding2018learning}, Oriented R-CNN~\cite{xie2021oriented}, and ReDet~\cite{han2021redet}. Some research enhances the detector by exploiting alignment features, e.g. R$^3$Det~\cite{yang2021r3det} and S$^2$A-Net~\cite{han2022align}. The angle regression may face boundary discontinuity~\cite{yu2024boundary} and remedies are developed, including modulated losses~\cite{yang2019scrdet, yang2022scrdet++, qian2021rsdet} that alleviate loss jumps, angle coders~\cite{yang2020arbitrary, yang2021dense, yang2022arbitrary, yu2023psc} that convert the angle into boundary-free coded data, and Gaussian-based losses~\cite{yang2021rethinking, yang2021learning, yang2023detecting, yang2023kfiou, murrugarra2024probabilistic} transforming rotated bounding boxes into Gaussian distributions. RepPoint-based methods~\cite{yang2019reppoints, hou2022grep, li2022oriented} provide alternatives that predict a set of points that bounds the spatial extent of an object. LMMRotate~\cite{li2025simple} and RSCoVLM~\cite{li2026rscovlm} explore OOD based on multimodal language model and perform object localization through autoregressive prediction.

\subsection{Point-Supervised Oriented Detection}
Recently, several methods for point-supervised oriented detection have been proposed: \textbf{1)} P2RBox~\cite{cao2023p2rbox}, PMHO~\cite{zhang2024pmho}, and PointSAM~\cite{liu2025pointsam} propose oriented detection with point prompts by employing the zero-shot Point-to-Mask ability of SAM~\cite{kirillov2023segment}. \textbf{2)} Point2RBox~\cite{yu2024point2rbox} introduces an end-to-end approach based on knowledge combination. \textbf{3)} PointOBB~\cite{luo2024pointobb, zhang2025pointobb} achieves RBox generation through scale consistency and multiple instance learning. \textbf{4)} PointOBB-v2~\cite{ren2024pointobbv2} learns a class probability map to generate pseudo RBox labels.

Among these methods, P2RBox, PMHO, and PointSAM rely on the SAM model pre-trained on massive labeled datasets, whereas Point2RBox requires one-shot examples for each category. In contrast, PointOBB series do not use many priors, but they necessitate two-stage training. 

\subsection{Other Weakly-Supervised Settings}

Compared with Point-to-RBox learning, another major branch of weakly supervised OOD adopts HBoxes as supervision. Recent studies have also explored combining multiple weak annotation forms within a unified framework. For example, Wholly-WOOD~\cite{yu2025whollywood} jointly exploits heterogeneous annotation types (Point, HBox, and RBox) in a unified framework. Alternatively, point and HBox supervision can be connected through cascade pipelines (e.g., Point-to-HBox-to-RBox), allowing advances in related weakly supervised settings to be transferred to Point-to-RBox learning.

HBox-to-RBox detection has attracted considerable attention. H2RBox~\cite{yang2023h2rbox} establishes a paradigm that restricts object orientations to a few candidate angles using geometric constraints derived from HBoxes, while a self-supervised branch suppresses incorrect predictions. H2RBox-v2~\cite{yu2023h2rboxv2} further exploits object reflection symmetry to improve localization accuracy. EIE-Det~\cite{wang2024explicit} introduces explicit and implicit equivariance branches to enforce rotation, position, aspect ratio, and scale consistency. KCR~\cite{zhu2023knowledge} transfers knowledge from mixed RBox- and HBox-annotated datasets, while other methods~\cite{iqbal2021leveraging,sun2021oriented} further improve performance by incorporating additional fully annotated data.

Point-to-HBox has also been widely investigated. P2BNet~\cite{chen2022pointtobox} samples candidate boxes around each annotated point and formulates detection as proposal classification. PSOD~\cite{gao2022weakly} performs point-supervised salient object detection using edge detection and adaptive masked flood fill.

Segmentation-based alternatives include Point2Mask~\cite{li2023point2mask}, which performs panoptic segmentation from single-point annotations, and SAM~\cite{kirillov2023segment}, which generates masks from point or HBox prompts. Although masks can be converted into RBoxes by minimum-area enclosing rectangles, such cascaded pipelines are generally less efficient and less accurate than dedicated oriented detection methods~\cite{yang2023h2rbox,yu2023h2rboxv2}.

\section{Methodology}\label{sec:methodology}

In brief, the definition of the Point-supervised Object Detection task is as follows: during the training phase, the model inputs consist of an image $I$ and the point annotations $P = \{(x_i, y_i)\}_{i=1}^{N}$ where $N$ denotes the number of instances in the image. (these points are typically, though not strictly, defined as the center points of instances). The training objective is to output the Rotated Bounding Box (RBox) representation $(x_{c}, y_{c}, w, h, \theta)$ and the instance category $cls$ for each instance, where $(x_{c}, y_{c}, w, h, \theta)$ denotes the precise circumscribed rectangle of the instance. During the inference phase, the input is solely the image $I$, and the model outputs the RBoxes $(x_{c}, y_{c}, w, h, \theta)$ of all potential instances in the image, along with their corresponding categories $cls$ and confidence scores.

\begin{figure*}[!tb] 
  \centering
  \includegraphics[width=\linewidth]{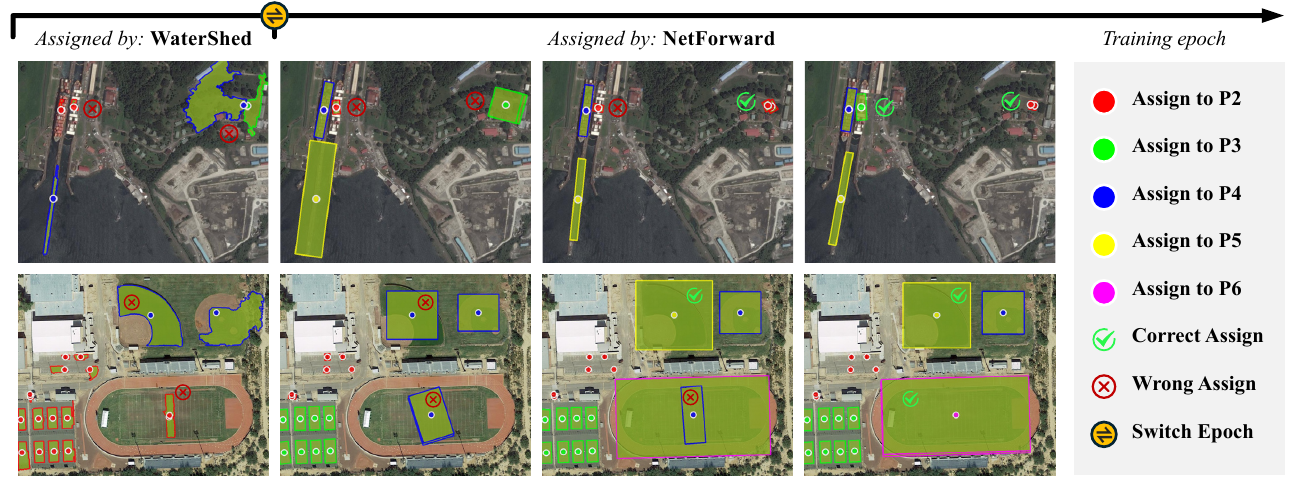}
  \caption{Workflow of Progressive Label Assignment (PLA). Points of different colors represent those assigned to different feature pyramid levels {P2, P3, P4, P5, P6} for label assignment. As training progresses, the label assignment strategy evolves. It begins using fixed Watershed regions in the early stages and transitions to leveraging dynamic, network-generated dimensions in the middle-to-late phases. This evolution guides ground truth points to be assigned to more suitable FPN levels over time.}
  \label{fig:pla}
\end{figure*}

Equivalently, oriented objects can also be represented by 2D Gaussian distributions $\mathcal{N}(\mu, \Sigma)$~\cite{yang2023detecting}:
\begin{equation} 
\begin{Bmatrix}
\mu=\begin{bmatrix}
x_c & y_c
\end{bmatrix},
&
\Sigma=\mathbf{R}\left[\begin{array}{cc} w/2 & 0 \\ 0 & h/2 \end{array}\right]^2 \mathbf{R}^\top
\end{Bmatrix},
\end{equation}
where 
\begin{equation} 
\mathbf{R}=\begin{bmatrix}
 \cos \theta & -\sin \theta \\
 \sin \theta & \cos \theta
\end{bmatrix}.
\label{equ:rotation}
\end{equation}

The core difficulty of this task lies in overcoming the extreme deficiency of scale and orientation information inherent in point annotations.

In the following, we first introduce four key components: \textbf{1)} label assignment for point supervision, \textbf{2)} self-supervised oriented box regularization, \textbf{3)} point-prompted pseudo label generation, and \textbf{4)} pseudo label utilization in Sec.~\ref{subsec:label_assignment} to Sec.~\ref{subsec:pseudo_label_utilization}.
Building upon these components, we then introduce a series of architectures progressively enhanced during our research in Sec.~\ref{subsec:frameworks}, where Point2RBox-v2 establishes the basic formulation, Point2RBox-v3 improves the detector architecture and incorporates point-prompted models, and Point2RBox++ unifies all components and with some modifications to establish a more effective and general framework.

\subsection{Label Assignment for Point Supervision}\label{subsec:label_assignment}

\subsubsection{Progressive Label Assignment}\label{subsubsec:pla}

\begin{algorithm}[!tb]
\caption{Progressive Label Assignment (PLA)}
\label{alg:algorithm_pla}
\textbf{Input}:\\
$e$ is the number of current training epoch \\
$E_{s}$ is the number of switch epoch \\
$P = \{(x_i, y_i)\}_{i=1}^{N}$ is a set of ground-truth points on the image \\
$V$ are the output Voronoi ridges (pixel coordinates) \\
$I$ is the input image \\
$M$ are the basin regions (pixel coordinates) corresponding to each annotated instance \\
$PL$ is a set of pseudo labels on the image \\
$L$ is the number of feature pyramid levels \\
$A$ is a set of all anchor points \\
$A_{l}$ is a set of anchor points on the $l$-th pyramid levels \\
$a_{l}$ is an anchor point of $A_{l}$ \\
\textbf{Output}:\\
$Pos$ is a set of positive samples \\
$Neg$ is a set of negative samples 

\begin{algorithmic}[1] 
\IF {$e < E_{s}$ }
  \STATE V = Voronoi (P)
  \STATE M = Watershed (I, P, V)
  \STATE PL = minAreaRect (M)
  \STATE Pos, Neg = StandardLabelAssign (PL, A)
\ELSE
  \STATE $PL \leftarrow \varnothing$
  \FOR {each $i \in P$}
    \STATE Initialize candidate set: $C_{i} \leftarrow \varnothing$
    \FOR {each level $l \in [1, L]$}
      \STATE Select the pred box with the closest $a_{l}$ to $i$: $B_{l}$
      \STATE $C_{i} \leftarrow C_{i} \cup \{B_{l}\}$
    \ENDFOR
    \STATE $PL_{i} = \arg\max_{b \in C_{i}} \operatorname{score}(b)$
    \STATE $PL \leftarrow PL \cup \{PL_{i}\}$
  \ENDFOR
  \STATE Pos, Neg = StandardLabelAssign (PL, A)
\ENDIF
\end{algorithmic}
\end{algorithm}

For both anchor-free~\cite{tian2019fcos} and anchor-based~\cite{lin2017focal} object detection algorithms, the scale information of objects plays an indispensable role in label assignment. Points lack scale, rendering label assignment infeasible.

Unlike previous works that directly use a single FPN~\cite{lin2017feature} layer, we re-adopted the standard Feature Pyramid Network (FPN) architecture and the label assignment strategy. In the early training stage, we leverage watershed-based pseudo labels to provide initial scale priors, which compensate for the missing scale information in point annotations. The details of the watershed algorithm are deferred to Sec.~\ref{subsubsec:voronoi_watershed}.

Static segmentation algorithms such as watershed produce immutable segmentation regions. When such algorithms yield suboptimal segmentation for specific samples, the resulting defects persist throughout the entire training cycle without correction. Consequently, during the mid-to-late training phases, we utilize the forward network-predicted boxes associated with each ground point (GT) point to supply requisite dimension information for label assignment. For each feature level in the FPN, it selects the predicted boxes from the anchor point closest to the target point as the candidate boxes. The final pseudo label is then chosen from these candidate boxes based on their corresponding confidence scores. The computation of pseudo labels can be represented by
the formula:
\begin{equation}
PL_{i} = \arg\max_{b \in C_{i}} \operatorname{score}(b),
\end{equation}
where $PL_{i}$ is the Pseudo Label for instance $i$; $C_i$ is the set of candidate prediction boxes, each selected from one FPN level by picking the box whose anchor point is closest to the ground truth point $i$; $\operatorname{score}(\cdot)$ is the raw classification confidence directly output by the detection network. This approach can partially mitigate label assignment issues caused by solely relying on fixed segmentation regions generated by the watershed algorithm. Algorithm~\ref{alg:algorithm_pla} outlines the workings of the proposed method.

The improvement of the above design is verified in the Table~\ref{tab:abl_mod} and Table~\ref{tab:abl_pla} of the ablation study.  Fig.~\ref{fig:pla} illustrates the limitations of using fixed segmentation regions, such as those generated by watershed, for label assignment scale information. It also shows how, in the later stages of training, the dynamic forward predictions of the network progressively improve label assignment accuracy.

\subsubsection{Upper Bound Analysis}\label{subsec:upper_bound}
Beyond designing an effective label assignment strategy, this subsection aims to quantitatively answer the following question: What is the upper bound of performance improvement that can be achieved solely by refining the label assignment module within this task setting? A key contextual note is that the DOTA-v1.0 dataset provides ground-truth oriented bounding boxes. Leveraging this information, we construct an analytical framework as follows: During training, we still use only point supervision for loss computation, but we incorporate the ground-truth rotated bounding boxes from the training set specifically for label assignment. The experimental results are presented in Table~\ref{tab:label_assign_upper_bound_analysis}, which demonstrate both the importance of label assignment for point-supervised tasks and the superiority of our proposed PLA module.

\subsection{Self-Supervised Oriented Box Regularization}\label{subsec:self_supervision}
Since point-supervised object detection lacks angular and scale information as supervisory signals, we approach this problem from a self-supervision perspective and propose three components: \textbf{View Consistency Learning}, \textbf{Gaussian Overlap Regularization}, and \textbf{Edge Alignment}.

\begin{figure*}[t]
\centering
\includegraphics[width=\linewidth]{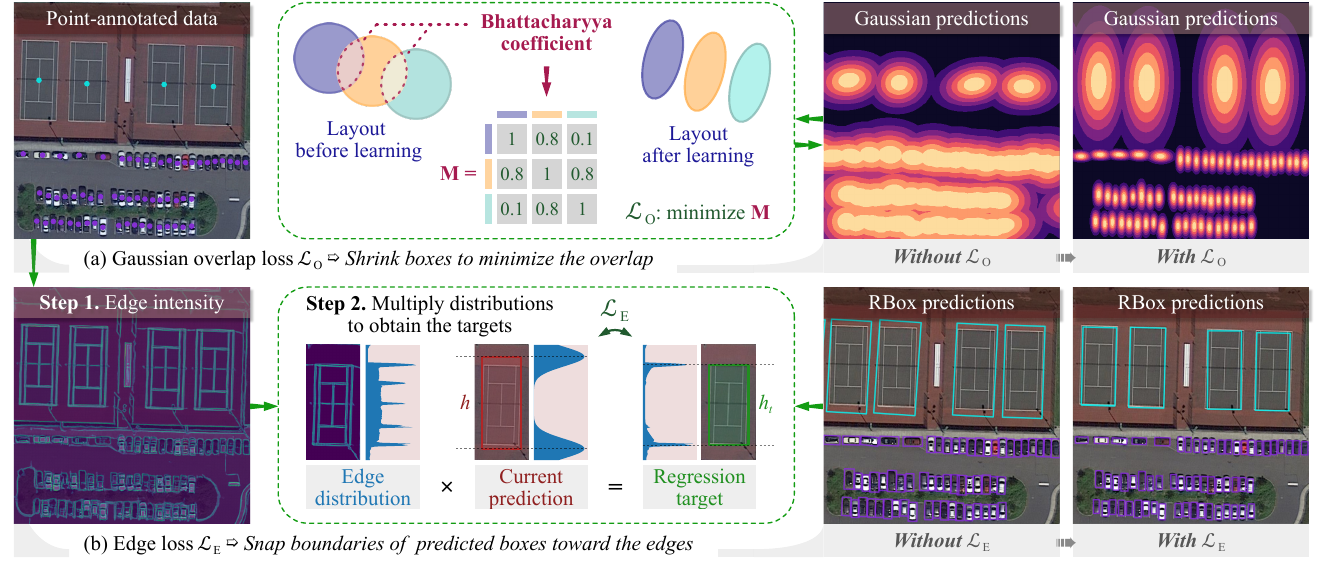}
\caption{To illustrate the procedure of the two newly proposed loss functions and their impact on the learning results. (a) Gaussian overlap loss (see Sec.~\ref{subsubsec:gaussian_overlap_loss}). (b) Edge loss (see Sec.~\ref{subsubsec:edge_loss}).}
\label{fig:point2rbox-v2-loss}
\vspace{-6pt}
\end{figure*}

\subsubsection{View Consistency Learning}\label{subsubsec:view_consistency}
Proven effective in learning the rotation of objects~\cite{yu2023h2rboxv2}, in this work, symmetry-aware learning is extended to Gaussian-based OOD. In the left part of Fig.~\ref{fig:arch}, the training image $I$ is transformed (randomly selected from rotation, flip, and scale, see Table~\ref{tab:abl_pro}) to generate an augmented view as:
\begin{equation} 
I_\mathrm{aug} = \alpha I,
\end{equation}
where
\begin{equation} 
\alpha = \begin{bmatrix}
 \cos r & -\sin r \\
 \sin r & \cos r
\end{bmatrix}^{t_1}
\begin{bmatrix}
 1 & 0 \\
 0 & -1
\end{bmatrix}^{t_2}
\begin{bmatrix}
 s & 0 \\
 0 & s
\end{bmatrix}^{t_3},
\end{equation}
where $(t_1, t_2, t_3) = (1, 0, 0)$ when rotation is selected, $(0, 1, 0)$ when flip, $(0, 0, 1)$ when scale. $r$ and $s$ are the random amount of rotation and scale, $s \in (0.5, 0.9)$.

By feeding both $I$ and $I_\text{aug}$ into the network, we obtain two sets of output Gaussian distributions and angles:
\begin{equation} 
\left\{\begin{array}l
\left ( \Sigma, \theta
\right ) = f_\mathrm{nn}\left ( I \right ) \\
\left ( \Sigma_\mathrm{aug}, \theta_\mathrm{aug}
\right ) = f_\mathrm{nn}\left ( I_\mathrm{aug} \right )
\end{array}\right..
\end{equation}

The consistency loss is calculated between the two sets so that the network learns the size and rotation variation:
\begin{equation} 
\mathcal{L}_\mathrm{ss} = L_\mathrm{GWD}\left ( \alpha\Sigma\alpha^\top, \Sigma_\mathrm{aug} \right ) 
\!+\! L_\mathrm{ANG}\left ( m\theta \!+\! r, \theta_\mathrm{aug} \right ),
\end{equation}
where $r$ is the rotation angle and $m=1$ when rotation is selected; $(m,r)=(-1,0)$ when flip; $(m,r)=(1,0)$ when scale. $L_\text{GWD}\left (\cdot\right )$ is Gaussian Wasserstein Distance Loss~\cite{yang2023detecting} and $L_\text{ANG}\left (\cdot\right )$ is defined as:
\begin{equation} 
L_\text{ANG}\left ( \theta_1, \theta_2 \right ) =\min_{k\in \mathbb{Z}} \left ( \operatorname{smooth}_{L1}\left ( \theta_1, k\pi+\theta_2  \right ) \right ),
\end{equation}
where $\min\left ( \cdot \right )$ regresses the prediction toward the closest target to circumvent the periodicity problem~\cite{yu2023h2rboxv2}.

\subsubsection{Gaussian Overlap Regularization}\label{subsubsec:gaussian_overlap_loss}
As mentioned, oriented objects can be represented by 2D Gaussian distributions $\mathcal{N}(\mu, \Sigma)$. The overlap volume between two distributions $\mathcal{N}_1(\mu_1, \Sigma_1)$ and $\mathcal{N}_2(\mu_2, \Sigma_2)$ can be approximated by the Bhattacharyya coefficient~\cite{yang2023detecting} as:
\begin{equation} 
B\left(\mathcal{N}_1, \mathcal{N}_2 \right) = \exp\!\left( - \frac{1}{8} \mu^\top \Sigma^{-1} \mu \right) \!\cdot\! \frac{|\Sigma_1|^{1/4} |\Sigma_2|^{1/4}}{| \Sigma |^{1/2}},
\end{equation}
where $\mu = \mu_2 - \mu_1$, $\Sigma = \frac{1}{2}(\Sigma_1 + \Sigma_2)$, $ |\Sigma| $ denotes the determinant of the covariance matrix.

Based on the above equation, we build a Gaussian overlap matrix $\mathbf{M} \in \mathbb{R}^{N\times N}$ for each scene image as:
\begin{equation} 
\mathbf{M}_{i,j} = B\left ( \mathcal{N}_i, \mathcal{N}_j \right ),
\end{equation}
where $i,j = 1, 2, \dots, N$; $N$ is the distribution count (or the instance count) within one training image.

The Gaussian overlap loss can then be expressed as:
\begin{equation} 
\mathcal{L}_O = \frac{1}{N} \sum_{i \neq j}  \left ( \mathbf{M}_{i,j} \right ),
\end{equation}
where $i \neq j$ omits diagonal elements.
With this loss, the detector learns to arrange instances (see Fig.~\ref{fig:point2rbox-v2-loss}a) based on the mutual exclusivity among instances.

\subsubsection{Edge Alignment}\label{subsubsec:edge_loss}
To make size learning more accurate, we propose the edge loss to snap the boundaries toward the edges (see Fig.~\ref{fig:point2rbox-v2-loss}b).

First, a region $\mathbf{U} \in \mathbb{R}^{(2K+1)\times (2K+1)}$ around each predicted RBox is extracted via Rotated RoI Align~\cite{he2017maskrcnn}:
\begin{equation} 
\mathbf{U} = \operatorname{RoIAlign}\left ( \operatorname{E}\left ( I \right ) ,\left ( x_c, y_c, \beta w, \beta h, \theta \right )  \right ) ,
\end{equation}
where $\operatorname{E}\left ( \cdot \right )$ is the edge detection function~\cite{soria2023teed}. We set $K=24$ and $\beta=1.6$ in our experiments (see Table~\ref{tab:abl_edgeparam}).

By calculating the sum of each row of $\mathbf{U}$, the edge distribution in $y$ direction can be obtained as:
\begin{equation} 
e_i = \sum_{j=1}^{2K+1} (\mathbf{U}_{(K+1-i),j} + \mathbf{U}_{(K+1+i),j}),
\end{equation}
where $i = 1, 2, \dots, K$, indicating that the upper half of $\mathbf{U}$ is reversed and added to the lower half.

Meanwhile, the current prediction of the edge can also be softened into a distribution as: 
\begin{equation} 
\lambda_i = \exp\left(-\frac{(i - K / \beta)^2}{2{\sigma_E}^2}\right),
\end{equation}
where $i = 1, 2, \dots, K$; $\sigma_E$ is set to 6. Note that we crop $\mathbf{U}$ based on the predicted RBox, thus $\lambda_i$ is always the same.

Multiplying the two distributions yields the target:
\begin{equation} 
h_{t} = \frac{\beta h}{K} \cdot \arg\max_{i \in \{1, \dots, K\}} \left( e_{i} \cdot \lambda_{i} \right),
\end{equation}
where $h_t$ is the regression target of height. Likewise, the width target $w_t$ is calculated along $x$ direction.

The edge loss is then obtained as:
\begin{equation} 
\mathcal{L}_E = \operatorname{smooth}_{L1}\left ( \begin{bmatrix}
w & h
\end{bmatrix}, 
\begin{bmatrix}
w_t & h_t
\end{bmatrix}
\right ).
\end{equation}

Note that $\mathcal{L}_E$ merely refines the width and height of boxes, without involving the angle regression.

\subsection{Point-Prompted Pseudo Label Generation}\label{subsec:pseudo_label_generation}

\subsubsection{Voronoi-Guided Watershed}\label{subsubsec:voronoi_watershed}

A Voronoi diagram~\cite{aurenhammer1991voronoi} is a partitioning of a space based on a set of points. Point annotations can be effectively utilized to calculate a Voronoi diagram, where a distinct polygon region is assigned to each point-annotated instance. The watershed algorithm~\cite{vincent1991watersheds}, on the other hand, is a region segmentation technique that treats the intensity of pixels as a topographic surface, identifying regions as ``catchment basins''.

The calculation of Voronoi ridges can be formulated as:
\begin{equation} 
\mathbf{V} = \operatorname{Voronoi}(P),
\end{equation}
where $P$ are the annotated points within a training image; $\mathbf{V}$ are the output Voronoi ridges (pixel coordinates).

Interestingly, we find that Voronoi diagrams can be utilized as initial markers for watershed to obtain a region for each instance. In concrete terms, the points $P$ can be employed as foreground markers, while the Voronoi ridges $V$ can act as background boundaries:
\begin{equation} 
\mathbf{M}_\mathrm{Watershed} = \operatorname{Watershed}(I, P, \mathbf{V}) ,
\end{equation}
where $\mathbf{M}_\mathrm{Watershed}$ are the output basin regions (pixel coordinates) corresponding to each annotated instance.

\subsubsection{Point-Prompted Foundation Models}\label{subsubsec:ppfm} Built upon a promptable foundation, the Segment Anything Model (SAM)~\cite{kirillov2023segment} is inherently capable of extrapolating its segmentation capacity in a zero-shot manner across novel image domains and heterogeneous tasks. Specifically, given an input image $I \in \mathbb{R}^{H \times W \times 3}$, the point-prompting mechanism of SAM can be formulated as a mapping function that ingests a set of sparse geometric cues. Let $\mathcal{P} = \{(\mathbf{p}_i, l_i)\}_{i=1}^N$ denote the input point prompt set, where $\mathbf{p}_i = (x_i, y_i) \in \mathbb{R}^2$ represents the $2\text{D}$ pixel coordinates indicating object locations, and $l_i \in \{0, 1\}$ is the corresponding binary label specifying whether the point belongs to the foreground ($l_i = 1$) or background ($l_i = 0$). 

Upon receiving the image $I$ and the prompt set $\mathcal{P}$, the model generates a dense segmentation prediction and its associated quality assessment, which can be expressed as:
\begin{equation}
    \{\mathbf{M}_{\mathrm{SAM}}, \mathbf{S}\} = \operatorname{SAM}(I, \mathcal{P}),
\end{equation}
where $\mathbf{M}_{\mathrm{SAM}}\in\{0,1\}^{N\times3\times H\times W}$ represents the predicted binary masks, with $3$ denoting the number of generated mask candidates. In parallel, $\mathbf{S}\in[0,1]^{N\times 3}$ is a matrix of confidence scores, where each entry quantifies the predicted quality of the corresponding mask candidate.

We choose the lightweight MobileSAM~\cite{mobile_sam} as our SAM model. On DOTA-v1.0, its AP$_{50}$ is the same as the result obtained using the basic SAM model, but its training time is 10 hours less than that of the basic one.

\subsection{Pseudo Label Utilization}\label{subsec:pseudo_label_utilization}

\subsubsection{Single Pseudo Label Supervision}\label{subsubsec:voronoi_watershed_loss}

By rotating the pseudo mask $\mathbf{M}$ to align with the direction of the current prediction, the regression target of width and height can be expressed as:
\begin{equation} 
\begin{bmatrix}
w_t \\
h_t
\end{bmatrix} = 2\max \left |  \mathbf{R}^\top
\left ( \mathbf{M}- \begin{bmatrix}
x_c \\
y_c
\end{bmatrix} \right )  \right | ,
\end{equation}
where $\left(
 x_c, y_c, w, h, \theta
\right)$ is the current prediction; $\mathbf{R}$ is defined by Eq. (\ref{equ:rotation}); $w_t$ and $h_t$ are detached to stop the gradient.

Afterward, the loss to regress the width and height of objects can be calculated as:
\begin{equation} 
\mathcal{L}_W = L_\text{GWD}\!\left (\! \begin{bmatrix}
 w/2 & 0 \\
 0 & h/2
\end{bmatrix} ^{2}\!,\begin{bmatrix}
 w_t/2 & 0 \\
 0 & h_t/2
\end{bmatrix} ^{2} \right ) ,
\end{equation}
where $L_\text{GWD}\left (\cdot\right )$ is Gaussian Wasserstein Distance Loss~\cite{yang2023detecting}.

\subsubsection{Multi-Pseudo with Prior-Based Selection}\label{subsubsec:multi-pseudo-prior}

In Sec.~\ref{subsec:pseudo_label_generation}, we elaborate on two distinct paradigms for pseudo-label generation. 
To harness their complementary strengths while circumventing their respective limitations, 
we propose the Prior Guided Dynamic Mask loss ($\mathcal{L}_{\mathrm{PGDM}}$).

Images with a sparse instance count ($ N \le N_\mathrm{thr}$) are directed to a SAM branch, while denser scenes are processed by the Voronoi Watershed branch. This strategy enhances segmentation accuracy for difficult cases without a significant computational overhead, preserving the efficiency of the Voronoi Watershed method in dense scenes.

In Section~\ref{subsubsec:ppfm}, we introduce that the output of SAM comprises multiple candidate masks along with their associated scores. However, in practice, we observe that these scores are ill-suited to our specific scenario: candidate masks that are visually inconsistent with human judgment frequently receive the highest scores. To select the optimal mask from the candidates generated by SAM, we use five indicators to score each mask based on prior knowledge. 

\textbf{Center Alignment.} This metric checks if the prompt point is inside the mask's minimum area bounding rectangle. If not, the mask is heavily penalized. If it is inside, the score is calculated based on the distance between the prompt point and the center of the object.

\textbf{Color Consistency.} This metric evaluates color uniformity by calculating the weighted standard deviation of pixel values within the mask, giving higher weight to pixels near the prompt point.

\textbf{Rectangularity and Circularity.} These metrics quantify how closely the mask's shape resembles a rectangle or a circle.

\textbf{Aspect Ratio Reliability.} This metric checks if the aspect ratio of the mask's minimum area bounding rectangle is within a predefined range.

As shown in Table~\ref{tab:abl_mod}, PGDM achieves considerable performance improvements. However, this method involves a substantial number of hand-crafted design rules. The detailed calculation procedures of these five indicators are provided in the Supplementary Material.

\subsubsection{Multi-Pseudo with Min-Match Optimization}\label{subsubsec:multi-pseudo-min-match}

\begin{figure}[!t]
    \centering
    \includegraphics[width=\linewidth]{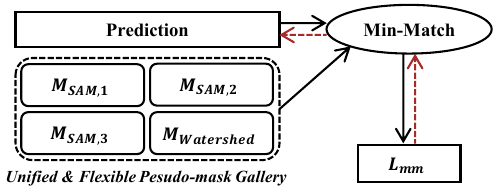}
    \caption{The holistic computational graph and gradient optimization flow of the proposed Min-Match Loss framework, structured for a compact single-column presentation. During the forward pass, GWD-based distances are estimated across all pseudo-label providers within the unified pesudo-mask gallery. Crucially, during the backward pass, the gradient flow (highlighted by the red dashed pathway) bypasses the static candidate labels and propagates strictly back to the network prediction for direct parameter updating.}
    \label{fig:min_match_loss_framework}
\end{figure}

\begin{figure}[!t]
    \centering
    \includegraphics[width=\linewidth]{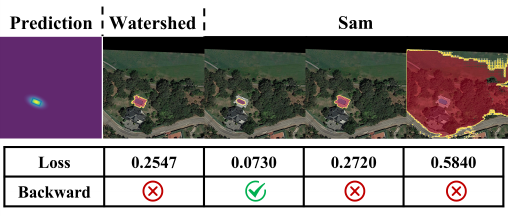}
    \caption{Visual illustration of the candidate mask selection mechanism guided by the proposed Min-Match Loss. Given the primary prediction (left), the computed loss values for four candidate masks are presented. The optimal match characterized by the minimum loss is emphasized with a checkmark ($\checkmark$), while the remaining sub-optimal candidates are denoted with crosses ($\times$).}
    \label{fig:min_match_loss_framework_png}
\end{figure}

In this subsection, we take a fundamental look at the problem of pseudo-label utilization. Previous practices often rely on subjective heuristics to categorize scenes into sparse and dense types, and then manually select different generation strategies accordingly. For instance, watershed is typically preferred for dense scenes, while SAM is considered more suitable for sparse ones. However, such hand-crafted rules lack both systematization and generalizability. To address this, we focus on two core questions: First, how can we quantitatively measure the quality of pseudo-labels generated by different methods? Second, how can we intelligently select the most appropriate one from a large pool of candidates for training?

To answer the first question, we design a pseudo-label evaluation algorithm, as detailed in Algorithm~\ref{alg:algorithm_mask_quality_evaluation}. Similar to the previous analysis of the label assignment module, this evaluation leverages the rotated bounding box annotations provided by the DOTA-v1.0 dataset. Taking watershed and SAM as examples, we first traverse the entire training set and offline generate segmentation masks for each object in every image. It is worth noting that SAM outputs three candidate masks per object by default. For each object, we compute the rotated bounding box of the mask produced by each algorithm and calculate its IoU with the corresponding ground-truth rotated box. Finally, we average these IoU values by category as the evaluation metric for each mask generation algorithm.

\begin{table}[!t]
\centering
\caption{Pseudo-label quality (IoU \%) across categories. ``SAM (native score)'' refers to the default highest-scoring output, while ``SAM (potential)'' represents the oracle upper bound by selecting the best among the three candidate masks. This analysis is conducted on the DOTA-v1.0 dataset. The best Pseudo-label quality  is in \textbf{bold} and \underline{underline}.}
\label{tab:ana_pseudo_label_quality}
\footnotesize
\setlength{\tabcolsep}{6pt}
\begin{tabular}{lccc}
\toprule
Category & Watershed & SAM (native) & SAM (potential) \\
\midrule
Plane & 47.53 & 41.49 & \textbf{\underline{53.65}} \\
Small-vehicle & 55.09 & 54.92 & \textbf{\underline{62.12}} \\
Large-vehicle & 50.16 & 57.08 & \textbf{\underline{65.72}} \\
Ship & 57.30 & 57.14 & \textbf{\underline{64.91}} \\
Harbor & 36.56 & 38.22 & \textbf{\underline{54.74}} \\
Bridge & \textbf{\underline{25.99}} & 10.65 & 25.72 \\
Tennis-court & 69.70 & 63.56 & \textbf{\underline{72.71}} \\
Baseball-diamond & 51.77 & 53.86 & \textbf{\underline{65.14}} \\
Soccer-ball-field & 29.35 & 46.45 & \textbf{\underline{59.30}} \\
Ground-track-field & 29.03 & 56.29 & \textbf{\underline{70.79}} \\
Swimming-pool & 46.77 & 58.69 & \textbf{\underline{64.95}} \\
Roundabout & 34.01 & 45.39 & \textbf{\underline{52.85}} \\
Basketball-court & \textbf{\underline{61.60}} & 18.25 & 35.81 \\
Storage-tank & 57.27 & 53.59 & \textbf{\underline{59.02}} \\
Helicopter & \textbf{\underline{56.60}} & 47.36 & 55.35 \\
\midrule
Average & 47.27 & 46.86 & \textbf{\underline{57.52}} \\
\bottomrule
\end{tabular}
\end{table}

\begin{figure}[!t]
    \centering
    \includegraphics[width=0.95\linewidth]{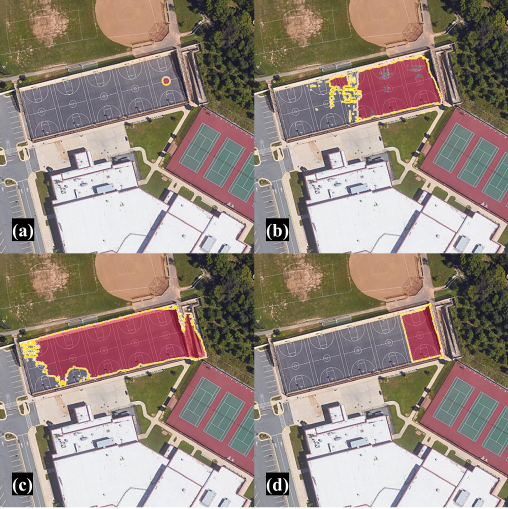}
    \caption{Visual comparison of pseudo-label mask candidates on a basketball court example, highlighting the challenge of low intra-class texture contrast. (a)--(c) Three distinct mask candidates generated by the Segment Anything Model (SAM). Due to the subtle texture variations and lack of distinct spectral boundaries among interconnected court components, SAM suffers from severe under-segmentation, over-segmentation, geometric distortion, or regional fragmentation. (d) The high-quality pseudo-label mask generated by the Watershed algorithm, which successfully overcomes the texture blurring effect and accurately restores the structured rectangular boundaries and regional integrity of the basketball court.}
    \label{fig:sam_basketball_badcase}
\end{figure}

Table~\ref{tab:ana_pseudo_label_quality} presents the evaluation results of pseudo-label quality on the DOTA-v1.0 dataset using the aforementioned pseudo-label generation methods. Overall, SAM with oracle mask selection (potential) achieves the highest average IoU (57.52\%), substantially outperforming both watershed (47.27\%) and the native SAM output (46.86\%). This indicates that SAM has strong potential for generating high-quality pseudo-labels for oriented objects, but its default selection mechanism often fails to realize this potential. Interestingly, watershed outperforms both SAM variants on one category: basketball-court (61.60\% vs. 35.81\% for SAM potential). This remarkable quantitative margin is qualitatively elucidated in Fig.~\ref{fig:sam_basketball_badcase}. As observed, while SAM possesses extensive open-world knowledge, it heavily struggles with the low intra-class texture contrast inherent in remote sensing courts. Consequently, SAM's predictions degenerate into severe under- or over-segmentation, geometric distortion, and regional fragmentation (Figs.~\ref{fig:sam_basketball_badcase}(a)–(c)). Conversely, by exploiting rigorous gradient boundaries and structural constraints, the watershed algorithm successfully rectifies these semantic ambiguities, restoring clean rectangular contours and preserving regional integrity (Fig.~\ref{fig:sam_basketball_badcase}(d)).

These quantitative findings offer two key insights that inform our pseudo-label selection strategy during training. First, SAM's native confidence scores are a poor proxy for true mask quality and must not be used as the selection criterion. Second, while SAM is generally the superior choice, watershed plays an irreplaceable complementary role, especially for certain object categories where SAM underperforms.

Building on the quantitative insights above, we now introduce a unified and extensible framework for pseudo-label selection. Instead of designing hand-crafted heuristics (e.g., distinguishing dense vs. sparse scenes or manually tuning selection rules), we construct a candidate set that aggregates pseudo-label masks from multiple sources. In the current implementation, this set includes the three candidate masks generated by SAM (denoted as $\mathbf{M}_{\mathrm{SAM}} = \{m_i\}_{i=1}^{3}$) and the single mask produced by watershed ($\mathbf{M}_{\mathrm{Watershed}}$). A key feature of this framework is its generality. The candidate set $\mathcal{C}$ serves as an open interface that can accommodate arbitrary pseudo-label sources, such as SAM, watershed, or any future models, without requiring any changes to the loss function or the training pipeline.
 This design makes our approach readily extensible and broadly applicable beyond the specific instantiations considered in this work.

Within this unified candidate set, we propose the \textbf{Min-Match Loss}, which automatically selects the most reliable pseudo-label for training. Specifically, during each training iteration, we compute the GWD-based loss between the predicted bounding box and every candidate mask in the set.
Only the smallest loss, corresponding to the candidate that best aligns with the current prediction, is retained and used for gradient backpropagation.
Formally,
\begin{equation}
\mathcal{L}_{\mathrm{mm}} = \min_{\mathbf{M} \in \mathcal{C}} \mathcal{L}_{\mathrm{W}}(w, h, \mathbf{M}),
\label{eq:topick_loss}
\end{equation}
where $\mathcal{C}$ denotes the unified candidate set (e.g., containing masks from SAM and watershed), and $\mathcal{L}_{\mathrm{W}}$ is defined in Sec.~\ref{subsec:pseudo_label_utilization}. This formulation eliminates the need for any manually designed selector logic and allows the optimizer to dynamically pick the most suitable pseudo-label on a per-instance basis. By framing selection as a minimization problem over a unified candidate pool, our framework generalizes gracefully to future extensions, making it a flexible and general solution for point-supervised oriented object detection. The holistic computational graph and gradient optimization flow of the proposed Min-Match Loss are illustrated in Fig.~\ref{fig:min_match_loss_framework}, with an intuitive visualization of the candidate mask selection mechanism provided in Fig.~\ref{fig:min_match_loss_framework_png}.

\subsection{Assembling Components into Frameworks}\label{subsec:frameworks}

The components introduced above can be flexibly assembled into progressively stronger frameworks. In this work, we present three instantiations, namely Point2RBox-v2, Point2RBox-v3, and Point2RBox++, each of which builds upon its predecessor by incorporating additional or more advanced components. Table~\ref{tab:component_assembly} summarizes the composition of each framework.

\subsubsection{Point2RBox-v2}

Point2RBox-v2 serves as our baseline framework, which includes the following components:
\begin{itemize}
    \item \textbf{Self-Supervision Regularization} (Sec.~\ref{subsec:self_supervision}): the full set of components, including View Consistency Learning (Sec.~\ref{subsubsec:view_consistency}), Gaussian Overlap Loss (Sec.~\ref{subsubsec:gaussian_overlap_loss}) and Edge Alignment (Sec.~\ref{subsubsec:edge_loss}).
    \item \textbf{Point-Prompted Pseudo Label Generation} (Sec.~\ref{subsec:pseudo_label_generation}): Voronoi-Guided Watershed (Sec.~\ref{subsubsec:voronoi_watershed}) module.
    \item \textbf{Pseudo Label Utilization} (Sec.~\ref{subsec:pseudo_label_utilization}): Single Pseudo Label Supervision (Sec.~\ref{subsubsec:voronoi_watershed_loss}) module.
\end{itemize}
Point2RBox-v2 establishes the core formulation and demonstrates the feasibility of learning oriented bounding boxes from point supervision alone.

\subsubsection{Point2RBox-v3}

Our next framework, Point2RBox-v3, builds upon the previous version and introduces two key improvements. First, it incorporates the progressive label assignment (PLA) module (Sec.~\ref{subsubsec:pla}), which dynamically provides scale information for FPN-based multi-scale learning. Second, it integrates a pseudo-label generation workflow empowered by point-prompted foundation models (Sec.~\ref{subsubsec:ppfm}). In terms of pseudo-label utilization, it shifts from the conventional single-pseudo-label supervision paradigm to a prior-based selection mechanism (Sec.~\ref{subsubsec:multi-pseudo-prior}). The resulting framework achieves significantly improved accuracy over Point2RBox-v2.

\subsubsection{Point2RBox++}

Point2RBox++ represents the most advanced framework in this work. It unifies and extends Pseudo Label Generation and Utilization components into a more general and extensible architecture. Unlike its predecessors, Multi-Pseudo with Min-Match Optimization (Sec.~\ref{subsubsec:multi-pseudo-min-match}) constructs a unified candidate set aggregating masks from diverse sources (e.g., SAM's three candidate masks and the watershed mask) and automatically selects the most reliable one by minimizing the GWD-based loss. This formulation eliminates hand-crafted selection heuristics and naturally accommodates future pseudo-label sources.
Point2RBox++ offers three key advantages over prior versions: \textbf{1)} it eliminates both the scene-density heuristics and the hand-crafted scoring function required by PGDM, removing all manually designed rules from the pseudo-label selection process; \textbf{2)} it provides a unified and extensible framework that can incorporate arbitrary pseudo-label sources; and \textbf{3)} it achieves the best overall performance, as demonstrated in our experiments. In addition, from a technical perspective, we upgrade MobileSAM to the more advanced SAM2.1, which yields further performance gains, as shown in Table~\ref{tab:dota_results_compliant}.

\begin{table}[!t]
\centering
\caption{Component assembly of the three proposed frameworks. \checkmark denotes inclusion.}
\label{tab:component_assembly}
\footnotesize
\setlength{\tabcolsep}{4pt}
\begin{tabular}{l|ccc}
\toprule
Component & v2 & v3 & ++ \\
\midrule
\rowcolor{gray!20}\multicolumn{4}{l}{$\blacktriangledown$ \textit{Label Assignment for Point Supervision (Sec.~\ref{subsec:label_assignment})}} \\ \hline
Progressive Label Assignment (Sec.~\ref{subsubsec:pla}) & & \checkmark & \checkmark \\
Upper Bound Analysis (Sec.~\ref{subsec:upper_bound}) & & & \checkmark \\
\midrule
\rowcolor{gray!20}\multicolumn{4}{l}{$\blacktriangledown$ \textit{Self-Supervised Oriented Box Regularization (Sec.~\ref{subsec:self_supervision})}} \\ \hline
View Consistency Learning (Sec.~\ref{subsubsec:view_consistency}) & \checkmark & \checkmark & \checkmark \\
Gaussian Overlap Regularization (Sec.~\ref{subsubsec:gaussian_overlap_loss}) & \checkmark & \checkmark & \checkmark \\
Edge Alignment (Sec.~\ref{subsubsec:edge_loss}) & \checkmark & \checkmark & \checkmark \\
\midrule
\rowcolor{gray!20}\multicolumn{4}{l}{$\blacktriangledown$ \textit{Point-Prompted Pseudo Label Generation (Sec.~\ref{subsec:pseudo_label_generation})}} \\ \hline
Voronoi-Guided Watershed (Sec.~\ref{subsubsec:voronoi_watershed}) & \checkmark & \checkmark & \checkmark \\
Point-Prompted Foundation Models (Sec.~\ref{subsubsec:ppfm}) & & \checkmark & \checkmark \\
\midrule
\rowcolor{gray!20}\multicolumn{4}{l}{$\blacktriangledown$ \textit{Pseudo Label Utilization (Sec.~\ref{subsec:pseudo_label_utilization})}} \\ \hline
Single Pseudo Label Supervision (Sec.~\ref{subsubsec:voronoi_watershed_loss}) & \checkmark & \checkmark & \checkmark \\
Multi-Pseudo with Prior-Based Selection (Sec.~\ref{subsubsec:multi-pseudo-prior}) & & \checkmark & \\
Multi-Pseudo with Min-Match Optimization (Sec.~\ref{subsubsec:multi-pseudo-min-match}) & & & \checkmark \\
\bottomrule
\end{tabular}
\end{table}

\begin{algorithm}[!tb]
\caption{Quantitative Evaluation of Generated Masks via Oriented Bounding Box IoU}
\label{alg:algorithm_mask_quality_evaluation}

\textbf{Input:}
\begin{itemize}[leftmargin=*]
    \item[] $\mathcal{D}$ denotes the DOTA-v1.0 dataset containing images, point annotations, and oriented bounding box annotations
    \item[] $B_{\mathrm{gt}}$ denotes the ground-truth oriented bounding box of each instance
    \item[] $\operatorname{Watershed}(\cdot)$ denotes the Watershed-based mask generation function
    \item[] $\operatorname{SAM}(\cdot)$ denotes the SAM-based mask generation function
\end{itemize}

\textbf{Output:}
\begin{itemize}[leftmargin=*]
    \item[] $\{\mathrm{IoU}_{\mathrm{Watershed}}(cls)\}_{cls=1}^{15}$ denote the per-category average IoU scores for Watershed-generated masks
    \item[] $\{\mathrm{IoU}_{\mathrm{SAM}}(cls)\}_{cls=1}^{15}$ denote the per-category average IoU scores for max-selected SAM masks
\end{itemize}

\begin{algorithmic}[1]

\STATE Initialize $\mathcal{R}_{\mathrm{Watershed}}[cls] \leftarrow \varnothing$ and $\mathcal{R}_{\mathrm{SAM}}[cls] \leftarrow \varnothing$ for each category $cls \in \{1,\dots,15\}$

\FOR {each sample $\{I, P\} \in \mathcal{D}$}

    \STATE $\mathbf{M}_{\mathrm{Watershed}}\leftarrow \operatorname{Watershed}(I, P)$

    \FOR {each instance $(p_i,cls_i)$}

        \STATE \textbf{// Watershed branch}
        \STATE Extract the instance mask $\mathbf{M}_{\mathrm{Watershed}}^{(i)}$ from $\mathbf{M}_{\mathrm{Watershed}}$
        \STATE $B_{\mathrm{Watershed}}^{(i)}\leftarrow \operatorname{minAreaRect}(\mathbf{M}_{\mathrm{Watershed}}^{(i)})$
        \STATE $u_{\mathrm{Watershed}}^{(i)}\leftarrow \operatorname{IoU}(B_{\mathrm{Watershed}}^{(i)},B_{\mathrm{gt}}^{(i)})$
        \STATE $\mathcal{R}_{\mathrm{Watershed}}[cls_i]\leftarrow\mathcal{R}_{\mathrm{Watershed}}[cls_i]\cup\{u_{\mathrm{Watershed}}^{(i)}\}$

        \STATE \textbf{// SAM branch}
        \STATE $\mathbf{M}_{\mathrm{SAM}}\leftarrow\operatorname{SAM}(I,p_i)$

        \FOR {$k=1$ to $3$}
            \STATE $B_{\mathrm{SAM}}^{(k)}\leftarrow\operatorname{minAreaRect}(\mathbf{M}_{\mathrm{SAM}}^{(k)})$
            \STATE $u_{\mathrm{SAM}}^{(k)}\leftarrow\operatorname{IoU}(B_{\mathrm{SAM}}^{(k)},B_{\mathrm{gt}}^{(i)})$
        \ENDFOR

        \STATE $u_{\mathrm{SAM}}\leftarrow\max(u_{\mathrm{SAM}}^{(1)},u_{\mathrm{SAM}}^{(2)},u_{\mathrm{SAM}}^{(3)})$

        \STATE $\mathcal{R}_{\mathrm{SAM}}[cls_i]\leftarrow\mathcal{R}_{\mathrm{SAM}}[cls_i]\cup\{u_{\mathrm{SAM}}\}$

    \ENDFOR

\ENDFOR

\FOR {each category label $cls\in\{1,\dots,15\}$}

    \STATE $\mathrm{IoU}_{\mathrm{Watershed}}(cls)
    \leftarrow
    \frac{\sum_{u\in\mathcal{R}_{\mathrm{Watershed}}[cls]}u}
    {|\mathcal{R}_{\mathrm{Watershed}}[cls]|}$

    \STATE $\mathrm{IoU}_{\mathrm{SAM}}(cls)
    \leftarrow
    \frac{\sum_{u\in\mathcal{R}_{\mathrm{SAM}}[cls]}u}
    {|\mathcal{R}_{\mathrm{SAM}}[cls]|}$

\ENDFOR

\STATE \textbf{return}
$\{\mathrm{IoU}_{\mathrm{Watershed}}(cls)\}_{cls=1}^{15}$,
$\{\mathrm{IoU}_{\mathrm{SAM}}(cls)\}_{cls=1}^{15}$

\end{algorithmic}
\end{algorithm}

\section{Experiments}

\subsection{Experimental Details}

\textbf{Implementation Details.} Experiments are carried out using PyTorch 1.13.1~\cite{paszke2019pytorch} and the rotation detection toolkit MMRotate 1.0.0~\cite{zhou2022mmrotate}. All experiments follow the same hyper-parameters (learning rate, batch size, optimizer, etc.). We adopt Average Precision (AP) as the primary evaluation metric. All models are based on the ResNet50~\cite{he2016deep} backbone and are trained using AdamW~\cite{loshchilov2018decoupled}.
\begin{enumerate}[leftmargin=*]
    \item \textbf{Learning rate}: Initialized at $5 \times 10^{-5}$, with a warm-up for 500 iterations, and divided by 10 at each decay step.
    \item \textbf{Epochs}: 12 for all datasets.
    \item \textbf{Augmentation}: Random flip for all datasets.
    \item \textbf{Image size}: Images from DOTA/STAR are split into 1,024 × 1,024 patches with an overlap of 200 pixels; scaled
 to 800 $\times$ 800 for others.
    \item \textbf{Multi-scale}: All experiments are evaluated without multi-scale techniques~\cite{zhou2022mmrotate}.
\end{enumerate}
\textbf{Datasets.} The experiments utilize six remote sensing datasets covering those used by the main counterparts:
\begin{itemize}[leftmargin=*]
    \item \textbf{DOTA}~\cite{xia2018dota}. DOTA-v1.0 contains 2,806 aerial images with 15 categories. DOTA-v1.5/2.0 are its extended versions with more small objects and new categories.
    \item \textbf{DIOR}~\cite{li2020object}. It is an aerial image dataset re-annotated with RBoxes based on its original HBox version~\cite{cheng2022anchor}, featuring high variation in object scale and high intra-class diversity.
    \item \textbf{STAR}~\cite{li2025star}. An extensive dataset for scene graph generation, covering over 210,000 objects with diverse spatial resolutions and 48 fine-grained categories.
    \item \textbf{RSAR}~\cite{zhang2025rsar}. A remote sensing dataset based on Synthetic Aperture Radar (SAR) imagery, containing 6 categories.
\end{itemize}

\subsection{Main Results on DOTA-v1.0}

\begin{table*}[!tb]
\fontsize{8pt}{10pt}\selectfont
\setlength{\tabcolsep}{1.2mm}
\setlength{\aboverulesep}{0.4ex}
\setlength{\belowrulesep}{0.4ex}
\centering
\caption{Detection performance of all categories and the mean AP$_\text{50}$ on the DOTA-v1.0.}
\resizebox{\textwidth}{!}{
\begin{tabular}{l|c|ccccccccccccccc|c}
\toprule
\textbf{Methods} & * & \textbf{PL}$^1$ & \textbf{BD} & \textbf{BR} & \textbf{GTF} & \textbf{SV} & \textbf{LV} & \textbf{SH} & \textbf{TC} & \textbf{BC} & \textbf{ST} & \textbf{SBF} & \textbf{RA} & \textbf{HA} & \textbf{SP} & \textbf{HC} & \textbf{AP}$_\text{50}$ \\ \hline

\rowcolor{gray!20} \multicolumn{18}{l}{$\blacktriangledown$ \textit{RBox-supervised OOD}} \\ \hline
RepPoints~\cite{yang2019reppoints} & \checkmark & 86.7 & 81.1 & 41.6 & 62.0 & 76.2 & 56.3 & 75.7 & 90.7 & 80.8 & 85.3 & 63.3 & 66.6 & 59.1 & 67.6 & 33.7 & 68.45 \\
RetinaNet~\cite{lin2017focal} & \checkmark & 88.2 & 77.0 & 45.0 & 69.4 & 71.5 & 59.0 & 74.5 & 90.8 & 84.9 & 79.3 & 57.3 & 64.7 & 62.7 & 66.5 & 39.6 & 68.69 \\
GWD~\cite{yang2021rethinking}  & \checkmark & 89.3 & 75.4 & 47.8 & 61.9 & 79.5 & 73.8 & 86.1 & 90.9 & 84.5 & 79.4 & 55.9 & 59.7 & 63.2 & 71.0 & 45.4 & 71.66 \\
FCOS~\cite{tian2019fcos} & \checkmark & 89.1 & 76.9 & 50.1 & 63.2 & 79.8 & 79.8 & 87.1 & 90.4 & 80.8 & 84.6 & 59.7 & 66.3 & 65.8 & 71.3 & 41.7 & 72.44 \\
S$^2$A-Net~\cite{han2022align}& \checkmark & 89.2 & 83.0 & 52.5 & 74.6 & 78.8 & 79.2 & 87.5 & 90.9 & 84.9 & 84.8 & 61.9 & 68.0 & 70.7 & 71.4 & 59.8 & \textbf{75.81} \\ \hline

\rowcolor{gray!20} \multicolumn{18}{l}{$\blacktriangledown$ \textit{HBox-supervised OOD}} \\ \hline
Sun et al.~\cite{sun2021oriented} & $\times$ & 51.5 & 38.7 & 16.1 & 36.8 & 29.8 & 19.2 & 23.4 & 83.9 & 50.6 & 80.0 & 18.9 & 50.2 & 25.6 & 28.7 & 25.5 & 38.60 \\
BoxInst-RBox~\cite{tian2021boxinst}$^2$ & $\times$ & 68.4 & 40.8 & 33.1 & 32.3 & 46.9 & 55.4 & 56.6 & 79.5 & 66.8 & 82.1 & 41.2 & 52.8 & 52.8 & 65.0 & 30.0 & 53.59 \\
H2RBox~\cite{yang2023h2rbox} & \checkmark & 88.5 & 73.5 & 40.8 & 56.9 & 77.5 & 65.4 & 77.9 & 90.9 & 83.2 & 85.3 & 55.3 & 62.9 & 52.4 & 63.6 & 43.3 & 67.82 \\
EIE-Det~\cite{wang2024explicit} & \checkmark & 87.7 & 70.2 & 41.5 & 60.5 & 80.7 & 76.3 & 86.3 & 90.9 & 82.6 & 84.7 & 53.1 & 64.5 & 58.1 & 70.4 & 43.8 & 70.10 \\
H2RBox-v2~\cite{yu2023h2rboxv2} & \checkmark & 89.0 & 74.4 & 50.0 & 60.5 & 79.8 & 75.3 & 86.9 & 90.9 & 85.1 & 85.0 & 59.2 & 63.2 & 65.2 & 70.5 & 49.7 & \textbf{72.31} \\ \hline

\rowcolor{gray!20} \multicolumn{18}{l}{$\blacktriangledown$ \textit{Point-supervised OOD}} \\ \hline
Point2Mask-RBox~\cite{li2023point2mask}$^2$ & $\times$ & 4.0 & 23.1 & 3.8 & 1.3 & 15.1 & 1.0 & 3.3 & 19.0 & 1.0 & 29.1 & 0.0 & 9.5 & 7.4 & 21.1 & 7.1 & 9.72 \\
P2BNet+H2RBox~\cite{yang2023h2rbox} & $\times$ & 24.7 & 35.9 & 7.1 & 27.9 & 3.3 & 12.1 & 17.5 & 17.5 & 0.8 & 34.0 & 6.3 & 49.6 & 11.6 & 27.2 & 18.8 & 19.63 \\
P2BNet+H2RBox-v2~\cite{yu2023h2rboxv2} & $\times$ & 11.0 & 44.8 & 14.9 & 15.4 & 36.8 & 16.7 & 27.8 & 12.1 & 1.8 & 31.2 & 3.4 & 50.6 & 12.6 & 36.7 & 12.5 & 21.87 \\
P2RBox~\cite{yu2024point2rbox} & $\times$ & 87.8 & 65.7 & 15.0 & \textbf{60.7} & 73.0 & 71.7 & 78.9 & 81.5 & 44.5 & 81.2 & 41.2 & 39.3 & 45.5 & 57.5 & 41.2 & 59.04 \\
PointOBB~\cite{luo2024pointobb} & $\times$ & 26.1 & 65.7 & 9.1 & \underline{59.4} & 65.8 & 34.9 & 29.8 & 0.5 & 2.3 & 16.7 & 0.6 & 49.0 & 21.8 & 41.0 & 36.7 & 30.08 \\
Point2RBox~\cite{yu2024point2rbox} & \checkmark & 62.9 & 64.3 & 14.4 & 35.0 & 28.2 & 38.9 & 33.3 & 25.2 & 2.2 & 44.5 & 3.4 & 48.1 & 25.9 & 45.0 & 22.6 & 34.07 \\
Point2RBox+SK~\cite{yu2024point2rbox} & \checkmark & 53.3 & 63.9 & 3.7 & 50.9 & 40.0 & 39.2 & 45.7 & 76.7 & 10.5 & 56.1 & 5.4 & 49.5 & 24.2 & 51.2 & 33.8 & 40.27 \\
Point2RBox+SK~\cite{yu2024point2rbox} & $\times$ & 66.4 & 59.5 & 5.2 & 52.6 & 54.1 & 53.9 & 57.3 & \textbf{90.8} & 3.2 & 57.8 & 6.1 & 47.4 & 22.9 & 55.7 & 40.5 & 44.90 \\
PointOBB-v2~\cite{ren2024pointobbv2} & $\times$ & 64.5 & 27.8 & 1.9 & 36.2 & 58.8 & 47.2 & 53.4 & \underline{90.5} & 62.2 & 45.3 & 12.1 & 41.7 & 8.1 & 43.7 & 32.0 & 41.68 \\
PMS-SAM-RSD~\cite{lu2025semantic} & \checkmark & 69.0 & 39.5 & 6.7 & 44.8 & 64.7 & 71.9 & 79.6 & 79.8 & 2.7 & 60.0 & 12.1 & 32.6 & 39.6 & 44.8 & 42.5 & 46.00 \\
PointOBB-v3~\cite{zhang2025pointobb} & \checkmark & 30.9 & 39.4 & 13.5 & 22.7 & 61.2 & 7.0 & 43.1 & 62.4 & 59.8 & 47.3 & 2.7 & 45.1 & 16.8 & 55.2 & 11.4 & 41.29 \\
PointOBB-v3~\cite{zhang2025pointobb} & $\times$ & 52.9 & 54.4 & 21.3 & 52.7 & 65.6 & 44.9 & 67.8 & 87.2 & 26.7 & 73.4 & 32.6 & 53.3 & 39.0 & 56.4 & 10.2 & 49.24 \\
\rowcolor{gray!20} Point2RBox-v2 (ours) & \checkmark & 78.4 & 52.7 & 8.3 & 40.9 & 71.0 & 60.5 & 74.7 & 88.7 & 65.5 & 72.1 & 24.4 & 26.1 & 30.1 & 50.7 & 21.0 & 51.00 \\
\rowcolor{gray!20} Point2RBox-v2 (ours) & $\times$ & 88.0 & \textbf{72.6} & 8.0 & 46.2 & \underline{79.6} & 76.3 & 86.9 & 89.1 & \textbf{79.7} & 82.9 & 26.2 & 45.3 & 45.8 & \underline{66.3} & 46.3 & 62.61 \\
\rowcolor{gray!20} Point2RBox-v2+PLA (ours) & \checkmark & 82.3 & 47.8 & 23.2 & 36.0 & 77.9 & 75.5 & 86.6 & 85.3 & 72.0 & 76.5 & 28.0 & 33.4 & 39.4 & 52.7 & 31.7 & 56.55 \\
\rowcolor{gray!20} Point2RBox-v2+PLA (ours) & $\times$ & 88.3 & 71.5 & 26.3 & 45.9 & 78.8 & \underline{76.9} & 87.5 & 86.9 & 74.6 & 83.1 & \textbf{47.7} & 45.2 & 49.0 & 60.7 & 46.7 & 64.61 \\
\rowcolor{gray!20} Point2RBox-v2+PLA+CS$^3$ (ours) & \checkmark & 84.6 & 51.5 & 25.4 & 37.2 & 78.7 & 75.3 & 86.5 & 86.4 & 75.8 & 74.9 & 31.3 & 33.6 & 40.2 & 54.5 & 34.2 & 58.00 \\
\rowcolor{gray!20} Point2RBox-v3 (ours) & \checkmark & 86.5 & 53.4 & \underline{35.7} & 37.5 & 78.8 & 75.3 & 86.3 & 86.6 & 66.0 & 80.2 & 29.7 & 49.9 & 36.7 & 59.1 & 32.5 & 59.61 \\
\rowcolor{gray!20} Point2RBox-v3 (ours) & $\times$ & \textbf{89.0} & \underline{72.5} & \textbf{41.6} & 45.1 & 79.4 & 76.4 & 87.7 & 85.1 & 75.7 & \textbf{84.8} & \underline{44.4} & 55.4 & 45.7 & 59.8 & 48.8 & 66.09 \\
\rowcolor{gray!20} Point2RBox++ (ours) & \checkmark & 86.7 & 56.2 & 31.3 & 45.2 & 78.8 & 74.9 & 86.9 & 85.7 & 74.4 & 81.7 & 18.7 & 46.8 & 41.0 & 61.7 & 39.6 & 60.64 \\
\rowcolor{gray!20} Point2RBox++ (ours) & $\times$ & 88.8 & 71.3 & 31.9 & 51.4 & 79.3 & 76.6 & \underline{87.8} & 87.8 & \underline{79.4} & 84.4 & 26.1 & \underline{56.8} & \underline{49.9} & \textbf{68.0} & \underline{52.1} & \underline{66.11} \\

\rowcolor{gray!20} Point2RBox++-SAM2$^4$ (ours) & \checkmark & 85.6 & 54.9 & 30.6 & 44.0 & 79.4 & 75.7 & 87.0 & 84.0 & 74.6 & 80.6 & 30.8 & 53.8 & 42.1 & 66.2 & 40.6 & 61.99 \\
\rowcolor{gray!20} Point2RBox++-SAM2 (ours) & $\times$ & \underline{88.9} & 72.1 & 32.2 & 49.9 & \textbf{79.9} & \textbf{77.2} & \textbf{87.9} & 87.2 & 78.6 & \underline{84.5} & 38.2 & \textbf{59.1} & \textbf{51.6} & \textbf{68.0} & \textbf{56.2} & \textbf{67.44} \\

\bottomrule
\specialrule{0pt}{2pt}{0pt}
\multicolumn{18}{l}{$^*$Comparison tracks: \checkmark = End-to-end training and testing; $\times$ = Generating pseudo labels to train the FCOS detector (two-stage training).} \\
\multicolumn{18}{l}{ P2RBox/PMS-SAM-RSD/Point2RBox-v3/Point2RBox++: Pre-trained SAM model; Point2RBox+SK: One-shot sketches for each class.} \\
\multicolumn{18}{l}{Point2RBox-v3: Prior-guided mask selection; Point2RBox++: Adaptive mask selection.} \\
\multicolumn{18}{l}{$^1$PL: Plane, BD: Baseball diamond, BR: Bridge, GTF: Ground track field, SV: Small vehicle, LV: Large vehicle, SH: Ship, TC: Tennis court,} \\
\multicolumn{18}{l}{$\,\;$BC: Basketball court, ST: Storage tank, SBF: Soccer-ball field, RA: Roundabout, HA: Harbor, SP: Swimming pool, HC: Helicopter.} \\
\multicolumn{18}{l}{$^2$RBox: The minimum rectangle operation is performed on the output Mask to obtain the RBox.} \\
\multicolumn{18}{l}{$^3$CS: CS denotes the abbreviation for Class-Specific Watershed. Sec.~\ref{subsubsec:class_specific_watershed} contains detailed information on Class-Specific Watershed.} \\
\multicolumn{18}{l}{$^4$SAM2: Upgrade MobileSAM to SAM 2.1. The best score is in \textbf{bold} and the second-best is in \underline{underline}.} \\
\bottomrule
\end{tabular}}
\label{tab:dota_results_compliant}
\vspace{-10pt}
\end{table*}

Table~\ref{tab:dota_results_compliant} compares Point2RBox-v2, Point2RBox-v3 and Point2RBox++ with SOTA methods. These methods can be categorized into two tracks: end-to-end setting and two-stage setting.

In the end-to-end setting, our proposed frameworks demonstrate two key advantages:

\begin{enumerate}[leftmargin=*]
  \item \textbf{Progressive improvement.} Our frameworks show consistent performance gains: Point2RBox-v2 achieves 51.00\%, Point2RBox-v3 improves to 59.61\%, and Point2RBox++ further advances to 60.64\%, validating the effectiveness of our successive methodological enhancements.
  
  \item \textbf{Superiority over previous SOTA.} Our Point2RBox++ achieves 60.64\%, substantially surpassing the previous best method PointOBB-v3 (41.29\%) by a large margin of 19.35 percentage points.
\end{enumerate}

In the two-stage training setting, where pseudo RBox labels are generated on the train/val sets to train a standard FCOS detector, our Point2RBox++ achieves 66.11\%, considerably surpassing the PointOBB series. Compared to PointOBB-v3 (49.24\%), this represents an improvement of 16.87 percentage points. It also outperforms the SAM-powered P2RBox (59.04\%) by 7.07 percentage points.

\textbf{Class-wise Analysis}. In Table~\ref{tab:dota_results_compliant}, we highlight the best and second-best performance in each of the 15 categories in \textbf{bold} and \underline{underlined}, respectively. Notably, among all categories, the top-two positions are both occupied by our proposed methods in 13 out of 15 cases. For the remaining two categories, our methods perform on par with the top-two entries in the TC (tennis-court) category, while a noticeable gap remains in the GTF (ground-track-field) category. Nevertheless, even within this challenging category, our methods exhibit consistent and progressive improvements across different variants, pointing to a clear direction for future work. We consider this as a promising avenue for further enhancing our framework.

\subsection{Results on More Datasets}

\begin{table*}[!tb]
\fontsize{8pt}{10pt}\selectfont
\setlength{\tabcolsep}{3mm}
\setlength{\aboverulesep}{0.4ex}
\setlength{\belowrulesep}{0.4ex}
\centering
\caption{AP$_{50}$ comparisons on the DOTA-v1.0/1.5/2.0, DIOR, STAR, and RSAR datasets.}
\resizebox{\textwidth}{!}{%
\begin{tabular}{l|c|ccccccc}
\toprule
\textbf{Methods} & * & \textbf{DOTA-v1.0} & \textbf{DOTA-v1.5} & \textbf{DOTA-v2.0} & \textbf{DIOR} & \textbf{STAR} & \textbf{RSAR} & \textbf{Avg.} \\
\hline

\rowcolor{gray!20} \multicolumn{9}{l}{$\blacktriangledown$ \textit{RBox-supervised OOD}} \\ \hline

RetinaNet~\cite{lin2017focal} & \checkmark & 68.69 & 60.57 & 47.00 & 54.96 & 21.80 & 57.67 & 51.78 \\
GWD~\cite{yang2021rethinking} & \checkmark & 71.66 & 63.27 & 48.87 & 57.60 & 25.30 & 57.80 & 54.08 \\
FCOS~\cite{tian2019fcos} & \checkmark & 72.44 & 64.53 & 51.77 & 59.83 & \textbf{28.10} & \textbf{66.66} & 57.22 \\
S$^2$A-Net~\cite{han2022align} & \checkmark & \textbf{75.81} & \textbf{66.53} & \textbf{52.39} & \textbf{61.41} & 27.30 & 66.47 & \textbf{58.32} \\
\hline

\rowcolor{gray!20} \multicolumn{9}{l}{$\blacktriangledown$ \textit{HBox-supervised OOD}} \\ \hline

Sun et al.~\cite{sun2021oriented} & $\times$ & 38.60 & - & - & - & - & - & - \\
H2RBox~\cite{yang2023h2rbox} & \checkmark & 70.05 & 61.70 & 48.68 & 57.80 & 17.20 & 49.92 & 50.89 \\
H2RBox-v2~\cite{yu2023h2rboxv2} & \checkmark & 72.31 & 64.76 & 50.33 & 57.64 & \textbf{27.30} & \textbf{65.16} & \textbf{56.25} \\
AFWS~\cite{lu2024afws} & \checkmark & \textbf{72.55} & \textbf{65.92} & \textbf{51.73} & \textbf{59.07} & - & - & - \\
\hline

\rowcolor{gray!20} \multicolumn{9}{l}{$\blacktriangledown$ \textit{Point-supervised OOD (e2e)}} \\ \hline

Point2RBox+SK~\cite{yu2024point2rbox} & \checkmark & 40.27 & 30.51 & 23.43 & 27.34 & 7.86 & 27.81 & 26.20 \\
PMS-SAM-RSD~\cite{lu2025semantic} & \checkmark & 46.00 & - & - & - & - & - & - \\
PointOBB-v3~\cite{zhang2025pointobb} & \checkmark & 41.20 & 31.25 & 22.82 & 37.60 & 11.31 & 15.84 & 26.67 \\
\rowcolor{gray!20} Point2RBox-v2 (ours) & \checkmark & 51.00 & 39.45 & 27.11 & 34.70 & 7.80 & 28.60 & 31.44 \\
\rowcolor{gray!20} Point2RBox-v3 (ours) & \checkmark & \underline{59.61} & \underline{48.34} & \underline{34.47} & \underline{41.50} & \underline{14.60} & \underline{40.80} & \underline{39.89} \\
\rowcolor{gray!20} Point2RBox++ (ours) & \checkmark & \textbf{61.98} & \boxed{50.66} & \textbf{36.28} & \textbf{43.30} & \textbf{16.70} & \textbf{48.10} & \textbf{42.84} \\
\hline

\rowcolor{gray!20} \multicolumn{9}{l}{$\blacktriangledown$ \textit{Point-supervised OOD (two-stage)}} \\ \hline

P2RBox~\cite{yu2024point2rbox} & $\times$ & 59.04 & - & - & - & - & - & - \\
PMHO~\cite{zhang2024pmho} & $\times$ & - & - & - & 46.20 & - & - & - \\
PointOBB~\cite{luo2024pointobb} & $\times$ & 30.08 & 10.66 & 5.53 & 37.31 & 9.19 & 13.80 & 17.76 \\
PointOBB-v2~\cite{ren2024pointobbv2} & $\times$ & 41.68 & 30.59 & 20.64 & 39.56 & 9.00 & 18.99 & 26.74 \\
PointOBB-v3~\cite{zhang2025pointobb} & $\times$ & 49.24 & 33.79 & 23.52 & 40.18 & 12.85 & 22.60 & 30.36 \\
\rowcolor{gray!20} Point2RBox-v2 (ours) & $\times$ & 62.61 & 54.06 & 38.79 & 44.45 & 14.20 & 30.90 & 40.84 \\
\rowcolor{gray!20} Point2RBox-v3 (ours) & $\times$ & \underline{66.09} & \textbf{56.86} & \underline{41.28} & \underline{46.40} & \underline{19.60} & \underline{45.96} & \underline{46.03} \\
\rowcolor{gray!20} Point2RBox++ (ours) & $\times$ & \textbf{67.41} & \boxed{56.14} & \textbf{42.31} & \textbf{48.50} & \textbf{22.30} & \textbf{54.50} & \textbf{48.53} \\

\bottomrule
\end{tabular}}\\[2pt]
\resizebox{\textwidth}{!}{%
\begin{tabular}{@{}p{\textwidth}@{}}
\textsuperscript{*} Comparison tracks: $\checkmark$ = End-to-end training and testing; $\times$ = Generating pseudo labels to train the FCOS detector (two-stage training). P2RBox/PMS-SAM-RSD/PMHO/Point2RBox-v3/Point2RBox++: Pre-trained SAM model; Point2RBox+SK: One-shot sketches for each class. Point2RBox-v3: Prior-guided mask selection; Point2RBox++: Adaptive mask selection. The best score is in \textbf{bold} and the second-best is in \underline{underline}. Due to the DOTA-v1.5 evaluation server outage, the \boxed{\text{boxed metrics}} are still based on MobileSAM; for all other datasets, they are based on SAM 2.1.\\
\bottomrule
\end{tabular}}
\label{tab:all_datasets_result}
\end{table*}

Table~\ref{tab:all_datasets_result} presents the AP$_{50}$ performance of our Point2RBox series (v2, v3, and ++) on six diverse benchmarks: DOTA-v1.0, DOTA-v1.5, DOTA-v2.0, DIOR, STAR, and RSAR. We make three key observations. 

First, consistent internal improvement. Across all datasets, the end-to-end (e2e) performance of our three frameworks shows steady and clear progression: Point2RBox-v2 → Point2RBox-v3 → Point2RBox++. This trend directly validates the effectiveness of our progressive design paradigm.

Second, dominance over prior methods. Across the six datasets, the best (in \textbf{bold}) and second-best (in \underline{underlined}) results are consistently achieved by our method series. No external method surpasses our top-two entries, demonstrating the strong generalization and competitiveness of our approach.

Third, two-stage scaling behavior. While the two-stage training strategy (generating pseudo labels to train FCOS) consistently serves as an effective performance booster, we observe varying scaling trends across datasets. On DIOR, RSAR and STAR, the two-stage performance continues to improve steadily from v2 to v3 to ++. On DOTA-v1.0, DOTA-v1.5 and DOTA-v2.0 however, the gains from two-stage training show signs of convergence, suggesting that the e2e framework is already approaching the performance ceiling, leaving limited room for further pseudo-label refinement.

\subsection{Ablation Studies}

Tables~\ref{tab:abl_lo}-\ref{tab:pseudo_label_utilization} display the ablation studies on DOTA-v1.0. ``E2E" denotes end-to-end training; ``FCOS" denotes two-stage training (\textit{i.e.} generating pseudo labels to train FCOS). The final values adopted are highlighted in gray. The preceding experiments have demonstrated the progressive improvements of our three frameworks on multiple benchmarks.

Tables~\ref{tab:abl_lo}-\ref{tab:abl_pro} and Table~\ref{tab:abl_edgeparam} present ablation studies on Point2RBox-v2, examining the impact of key hyperparameters, including loss weights, data augmentation ratios and edge loss parameters.

\textbf{Weight of each loss.} Tables~\ref{tab:abl_lo}-\ref{tab:abl_le} determine the weights of the proposed losses. Based on these experiments, the weights $(w_\text{O},w_\text{W},w_\text{E},w_\text{ss})$ are set to $(10, 5, 0.3, 1)$.

\textbf{Proportion of augmented views.} Table~\ref{tab:abl_pro} studies the proportion between rotation, flip, and scale. The results are reported with two-stage training (FCOS). Based on the results, the proportion is set to 68\%, 7\%, and 25\%.

\textbf{Edge loss parameters.} We set $K=24$ and $\beta=1.6$ as they are observed to discern the correct edges during code development. Table~\ref{tab:abl_edgeparam} provides a more precise ablation.

Tables~\ref{tab:abl_pla}-\ref{tab:abl_pgdmthres} present the ablation study on the parameters of the two introduced modules, PLA and PGDM, in Point2RBox-v3.

\textbf{Switch epoch of PLA}. Table~\ref{tab:abl_pla} studies the hyperparameter switch epoch of PLA. Our ablation study confirms that the phased assignment strategy is crucial. The two extreme methods, which using only network predictions (switch epoch = 0) or only watershed boxes (switch epoch = 12) for the entire training, performed substantially worse than a mid-training transition. The optimal switch epoch was found to be 3 or 6; we selected 6 for subsequent experiments.

\begin{table*}[!tb]
\fontsize{8.5pt}{10pt}\selectfont
\setlength{\tabcolsep}{6.2mm}
\setlength{\aboverulesep}{0.4ex}
\setlength{\belowrulesep}{0.4ex}
\begin{minipage}[t]{0.32\linewidth}
\centering
\caption{Ablation with weight $\mathcal{L}_\text{O}$.}
\begin{tabular}{c|cc}
\toprule
$w_\text{O}$ & {E2E} & {FCOS}\\ \midrule
3  & 48.76 & 61.62 \\
5  & 49.81 & 62.44 \\
\rowcolor{gray!20} 10 & \textbf{51.00} & \textbf{62.61}\\
30 & 45.88 & 57.83\\
\bottomrule
\end{tabular}
\label{tab:abl_lo}
\end{minipage}
\hfill
\begin{minipage}[t]{0.32\linewidth}
\centering
\caption{Ablation with weight $\mathcal{L}_\text{W}$.}
\begin{tabular}{c|cc}
\toprule
$w_\text{W}$ & {E2E} & {FCOS}\\ \midrule
3  & 50.85 & 56.78 \\
\rowcolor{gray!20} 5  & \textbf{51.00} & \textbf{62.61} \\
10 & 49.15 & 60.54 \\
30 & 42.84 & 52.53 \\
\bottomrule
\end{tabular}
\label{tab:abl_lw}
\end{minipage}
\hfill
\begin{minipage}[t]{0.32\linewidth}
\centering
\caption{Ablation with weight $\mathcal{L}_\text{E}$.}
\begin{tabular}{c|cc}
\toprule
$w_\text{E}$ & {E2E} & {FCOS} \\ \midrule
0.1 & 48.75 & 57.62 \\
0.3 & 51.00 & 62.61 \\
\rowcolor{gray!20}
0.5 & \textbf{51.36} & \textbf{62.63} \\
1.0 & 49.05 & 60.63 \\
\bottomrule
\end{tabular}
\label{tab:abl_le}
\end{minipage}
\end{table*}

\begin{table*}[!tb]
\fontsize{8.5pt}{10pt}\selectfont
\setlength{\tabcolsep}{6.2mm}
\setlength{\aboverulesep}{0.4ex}
\setlength{\belowrulesep}{0.4ex}
\begin{minipage}[t]{0.32\linewidth}
\centering
\caption{Ablation with weight $\mathcal{L}_\text{ss}$.}
\begin{tabular}{c|cc}
\toprule
$w_\text{ss}$ & {E2E} & {FCOS} \\ \midrule
0.1 & 49.28 & 59.66 \\
\rowcolor{gray!20} 1.0 & \textbf{51.00} & \textbf{62.61} \\
3.0 & 49.15 & 59.20 \\
\bottomrule
\end{tabular}
\label{tab:abl_lss}
\end{minipage}
\hfill
\begin{minipage}[t]{0.66\linewidth}
\setlength{\tabcolsep}{7.4mm}
\centering
\caption{Ablation with the proportion of augmented views in self-supervision.}
\begin{tabular}{c|c|c||c}
\toprule
{R / F / S} & {\textbf{DOTA}} & {R / F / S} & {\textbf{DOTA}} \\
 \midrule
90\% / 10\% / 0\% & 60.42 & 80\% / 20\% / 0\%  & 59.46 \\
75\% / 0\% / 25\% & 60.79 & 60\% / 15\% / 25\% & 62.38 \\
\cellcolor{gray!20}68\% / 7\% / 25\% & \cellcolor{gray!20}\textbf{62.61} & 38\% / 37\% / 25\% & 45.87 \\
45\% / 5\% / 50\% & 60.55 & 40\% / 10\% / 50\% & 60.49 \\
\bottomrule
\end{tabular}
\label{tab:abl_pro}
\end{minipage}
\end{table*}

\begin{table}[!tb]
\fontsize{8.5pt}{10pt}\selectfont
\setlength{\tabcolsep}{2.2mm}
\setlength{\aboverulesep}{0.4ex}
\setlength{\belowrulesep}{0.4ex}
\centering
\caption{Ablation with incremental addition of modules.}
\begin{tabular}{ccccccc|cc}
\toprule
\multicolumn{7}{c|}{\textbf{Modules}} & \multicolumn{2}{c}{\textbf{DOTA}} \\
$\mathcal{L}_\text{O}$ & $\mathcal{L}_\text{W}$ & $\mathcal{L}_\text{ss}$ & $\mathcal{L}_\text{E}$ & \textit{PLA} & $\mathcal{L}_\text{pgdm}$ & $\mathcal{L}_\text{mm}$ & {E2E} & {FCOS} \\ \midrule
\checkmark & & & & & & & 0.00 & 0.00 \\
\checkmark & \checkmark & & & & & & 41.54 & 52.98 \\
\checkmark & \checkmark & \checkmark & & & & & 46.64 & 54.26 \\
& \checkmark & \checkmark & \checkmark & & & & 48.58 & 59.56 \\
\checkmark & & \checkmark & \checkmark & & & & 38.94 & 48.44 \\
\checkmark & \checkmark & \checkmark & & & & & 47.08 & 55.05 \\
\checkmark & \checkmark & \checkmark & \checkmark & & & & 51.00 & 62.61 \\
\checkmark & \checkmark & \checkmark & \checkmark & & \checkmark & & 54.20 & 63.90 \\
\checkmark & \checkmark & \checkmark & \checkmark & \checkmark & & & 56.55 & 64.61 \\
\checkmark & \checkmark & \checkmark & \checkmark & \checkmark & \checkmark & & 59.61 & 66.09 \\
\rowcolor{gray!20} \checkmark & \checkmark & \checkmark & \checkmark & \checkmark & & \checkmark & \textbf{60.64} & \textbf{66.11} \\
\bottomrule
\end{tabular}
\label{tab:abl_mod}
\end{table}

\begin{table}[!tb]
\fontsize{8.5pt}{10pt}\selectfont
\setlength{\tabcolsep}{3.4mm}
\setlength{\aboverulesep}{0.4ex}
\setlength{\belowrulesep}{0.4ex}
\centering
\caption{Ablation with $K$ and $\beta$ in edge loss on DOTA (E2E), conducted with Point2RBox-v2.}
\begin{tabular}{c|c|c||c|c|c}
\toprule
16 & \cellcolor{gray!20}$K\!=\!24$ & 32 & 1.2 & \cellcolor{gray!20}$\beta\!=\!1.6$ & 2.0 \\ \midrule
50.87 & \cellcolor{gray!20}\textbf{51.00} & 48.08 & 48.14 & \cellcolor{gray!20}51.00 & \textbf{51.33} \\
\bottomrule
\end{tabular}
\label{tab:abl_edgeparam}
\vspace{-4pt}
\end{table}


\textbf{Hyperparameters of PGDM-Loss.} 
We investigated the hyperparameter $N_\mathit{thr}$, a threshold on the number of target instances used to define sparse scenes. A scene is classified as sparse if its instance count is no more than $N_\mathit{thr}$. As shown in Table~\ref{tab:abl_pgdmthres}, the model achieves optimal E2E performance of \textbf{59.6\%} at $N_\mathit{thr}=4$ and their two-stage training performance on the FCOS platform is very close. This indicates that the model is robust to the choice of $N_\mathit{thr}$ within a reasonable range, obviating the need for meticulous tuning. Notably, setting $N_\mathit{thr}$ to infinity, which directs all instances to the SAM branch, quadruples the training time and significantly degrades precision. 

\begin{table*}[!tb]
\fontsize{8pt}{10pt}\selectfont
\setlength{\tabcolsep}{1.2mm}
\setlength{\aboverulesep}{0.4ex}
\setlength{\belowrulesep}{0.4ex}
\centering

\begin{minipage}[t]{0.32\textwidth}
\setlength{\tabcolsep}{4.5mm}
\centering
\caption{Ablation with switch epoch of PLA.}
\begin{tabular}{c|cc}
  \toprule
  switch epoch & E2E & FCOS \\
  \midrule
  0 & 56.56 & 64.36 \\
  3 & 59.53 & \textbf{66.44} \\
  \rowcolor{gray!25}
  6 & \textbf{59.61} & 66.09 \\
  9 & 56.23 & 65.53 \\
  12 & 56.34 & 65.33 \\
  \bottomrule
\end{tabular}
\label{tab:abl_pla}
\end{minipage}
\hfill
\begin{minipage}[t]{0.32\textwidth}
\setlength{\tabcolsep}{3.1mm}
\centering
\caption{Ablation on sparse scene threshold in PGDM-Loss.}
\begin{tabular}{c|cc|c}
  \toprule
  Threshold & E2E & FCOS & Time \\
  \midrule
  0 & 56.55 & 64.61 & 13.6h \\
  \rowcolor{gray!25}
  4 & \textbf{59.61} & \textbf{66.09} & 19.5h \\
  8 & 58.90 & 66.10 & 23.5h \\
  $\infty$ & 57.20 & 66.10 & 79.0h \\
  \bottomrule
\end{tabular}
\label{tab:abl_pgdmthres}
\end{minipage}
\hfill
\begin{minipage}[t]{0.32\textwidth}
\setlength{\tabcolsep}{4.5mm}
\centering
\caption{Ablation with switch
epoch of Min-Match.}
\begin{tabular}{c|cc}
  \toprule
switch epoch & E2E & FCOS \\
  \midrule
  0 & 60.04 & 65.53\\
  4 & 60.20 & 66.20\\
  \rowcolor{gray!25}
  6 & \textbf{60.64} & \textbf{66.11}\\
  8 & 59.20 & 65.65\\
  12 & 56.6 & 64.6\\
  \bottomrule
\end{tabular}
\label{tab:switch_epoch_of_min_match}
\end{minipage}

\end{table*}

\begin{table*}[!tb]
\centering
\fontsize{8pt}{10pt}\selectfont

\begin{minipage}[t]{0.32\textwidth}
\setlength{\tabcolsep}{3.3mm}
    \centering
    \caption{Ablation with pseudo label utilization method.} 
    \label{tab:pseudo_label_utilization}
    \begin{tabular}{c|cc}
      \toprule
      Methods & E2E & FCOS \\
      \midrule
      native SAM score & 57.86 & 63.59\\
      prior-guide & 59.61 & 66.09\\
      SAM Min-Match & 59.84 & 65.94\\
      \rowcolor{gray!25}
      Unified Min-Match & \textbf{60.64} & \textbf{66.11}\\
      \bottomrule
    \end{tabular}
\end{minipage}
\hfill
\begin{minipage}[t]{0.32\textwidth}
\setlength{\tabcolsep}{4.2mm}
    \centering
    \caption{Upper bound analysis of the label assignment module.}
    \label{tab:label_assign_upper_bound_analysis}
    \begin{tabular}{c|cc}
        \toprule
        Methods & E2E & FCOS \\
        \midrule
        Point2RBox++ & 60.64 & 66.11 \\
        \rowcolor{gray!25}
        LA\_upper & \textbf{62.49} & \textbf{67.93} \\
        \bottomrule
    \end{tabular}
\end{minipage}
\hfill
\begin{minipage}[t]{0.32\textwidth}
\setlength{\tabcolsep}{2.7mm}
    \centering
    \caption{Results on non-remote-sensing domains.}
    \label{tab: non-remote-sensing-domains}
    \begin{tabular}{c|cc}
      \toprule
      Methods & OCDPCB & DIATOM \\
      \midrule
      Point2RBox-v2 & 36.4 & 69.0\\
      Point2RBox-v3 & 40.9 & 77.6\\
      \rowcolor{gray!25}
      Point2RBox++ & \textbf{41.0} & \textbf{77.8}\\
      \bottomrule
    \end{tabular}
\end{minipage}

\end{table*}

Tables~\ref{tab:switch_epoch_of_min_match}-\ref{tab:pseudo_label_utilization} present the ablation study on the pseudo-label utilization methods.

\begin{figure}[!t]
    \centering
    \includegraphics[width=0.85\linewidth]{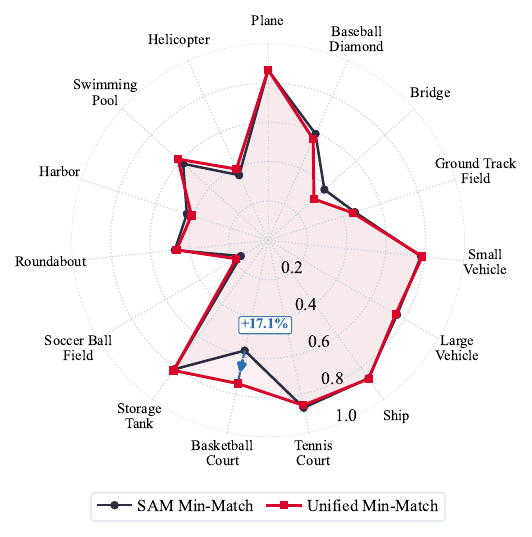}
    \caption{Macro comparison of SAM Min-Match and Unified Min-Match across 15 categories on the DOTA-v1.0 dataset. By expanding into a multi-source unified candidate set, a significant performance surge (+17.12 percentage points AP) is achieved in the \textit{Basketball Court} category.}
    \label{fig:sam_unified_min_match}
\end{figure}

\textbf{Pseudo Label Utilization Method.}
To verify the effectiveness of Multi-Pseudo with Min-Match Optimization, we conduct a comprehensive ablation study on different pseudo-label utilization methods, as summarized in Table~\ref{tab:pseudo_label_utilization}. 
We first implement a baseline method using the \textit{native SAM score} for mask selection, which achieves 57.86\% and 63.59\% mAP on E2E and FCOS, respectively. The prior-guide strategy (i.e., PGDM) applies a predefined threshold to distinguish between sparse and dense scenarios, and incorporates a hand-crafted mask scoring mechanism instead of relying on the native SAM score. This scheme yields a substantial performance gain, delivering 59.61\% mAP on E2E and 66.09\% on FCOS. The SAM Min-Match variant retains the sparse and dense scenario partition strategy. To improve the selection of SAM-generated candidate masks, it introduces a min-match loss that adaptively selects the most suitable mask from the candidate pool. This approach dispenses with hand-crafted heuristics yet performs on par with the prior-guide counterpart, yielding 59.84\% (E2E) and 65.94\% (FCOS). Building upon \textit{SAM Min-Match}, \textit{Unified Min-Match} aggregates both watershed-generated and SAM-produced masks into a unified pseudo-label candidate pool, and similarly employs the adaptive min-match loss. This full configuration advances the performance to the highest metrics of 60.64\% on E2E and 66.11\% on FCOS. Fig.~\ref{fig:sam_unified_min_match}  provides a detailed per-class performance breakdown for both the \textit{SAM Min-Match} and \textit{Unified Min-Match} schemes. Crucially, the primary performance gain of \textit{Unified Min-Match} stems from the \textit{Basketball Court} category. This localized surge strongly corroborates our analysis in Sec.~\ref{subsubsec:multi-pseudo-min-match} regarding the inherent limitations of SAM when dealing with targets featuring low intra-class texture contrast. By virtue of the unified framework, the min-match mechanism dynamically dispatches the pseudo-label generation to the Watershed branch whenever such challenging scenarios are encountered during training, ultimately yielding a substantial improvement of 17.12 percentage points in AP on this specific category.

\textbf{Ablation with switch
epoch of Min-Match.} In the final implementation of min-match, we do not directly adopt the minimum matching strategy between predictions and multiple pseudo-labels at the very beginning of training. Instead, we introduce a cold-start mechanism: we first warm up the model with single pseudo-label supervision, and then switch to the min-match strategy. Based on the ablation study in Table~\ref{tab:switch_epoch_of_min_match}, we set the switch epoch to 6.

\subsection{Generalization to Other Tasks and Domains}

Having established the effectiveness of our method on standard oriented object detection benchmarks, we now investigate its generalization capacity to two additional settings: (1) partial weakly-supervised learning task and (2) cross-domain object detection on datasets from other visual domains.

\subsubsection{Generalization to Partial Weakly-Supervised Learning}

We integrated this method into the ``Partially Weakly Supervised Oriented Object Detection", \textit{i.e.} PWOOD framework~\cite{liu2026pwood}, to demonstrate the universality and practicality of our approach. The operating principle of this framework is to train the model using a small portion of weakly labeled data (such as point annotations) and a large portion of unlabeled samples. We added our modules to the training process of the PWOOD framework and conducted experiments on the DOTA-v1.0 and DOTA-v1.5 datasets, setting the proportion of weakly labeled (point labeled) data to 20\%, and 30\% respectively.

As shown in Table~\ref{tab:abl_pwood_results}, these results indicate that the approach we adopted in this partially weakly-supervised environment is successful. We conducted ablation experiments and multi-data experiments. On both datasets, our modular approach demonstrates consistent and significant improvements across the three proposed variants.

The above experiments have confirmed that our method can be applied in partially weakly-supervised scenarios, significantly improving the performance of the PWOOD framework, whether in the case of only a small amount of weak supervision or with more supervision. This provides a powerful and cost-effective solution for oriented object detection.

\subsubsection{Generalization to Other Domains}  As shown in Table~\ref{tab: non-remote-sensing-domains}, the superiority of Point2RBox-v3 generalizes to non-remote sensing scenarios.

\textbf{OCDPCB\footnote{\url{https://doi.org/10.34740/kaggle/ds/5060183}.}}: OCDPCB is a dataset for oriented component detection in printed circuit boards aimed at automated
 optical inspection. The dataset consists of 636 images, of
 which 445 images are used for training and 191 for testing.
 The resolution of the images is 1280 × 1280.
 
\textbf{DIATOM\footnote{\url{https://doi.org/10.34740/kaggle/ds/1187591}.}}: Diatoms are a group of algae found in oceans, freshwater, moist soils, and surfaces. The dataset consists of 2197 images, of
 which 1758 images are used for training and 439 for testing.
 The resolution of the images is 2112 × 1584.

\begin{table}[!tb]
\setlength{\tabcolsep}{4.5mm}
\centering
\caption{Results on partially weakly supervised setting.}
\label{tab:abl_pwood_results}
\begin{tabular}{l|cc|cc}
\toprule
\multirow{2}{*}{\textbf{Method}} 
        & \multicolumn{2}{c|}{\textbf{DOTA-v1.0}} 
        & \multicolumn{2}{c}{\textbf{DOTA-v1.5}} \\
        \cmidrule{2-3} \cmidrule{4-5}
        & 20\% & 30\% & 20\% & 30\% \\
        \midrule
        PointRBox-v2     & 45.01 & 49.12 & 41.54 & 43.02 \\
        Point2RBox-v3    & 52.22 & 58.02 & 47.05 & 50.51 \\
        \rowcolor{gray!25}
        Point2RBox++     & \textbf{53.21} & \textbf{58.21} & 
           \textbf{48.37} & \textbf{52.16} \\
        \bottomrule
\end{tabular}
\end{table}

\section{Discussion}
This section discusses two aspects of our approach. We first analyze the limitation of the Watershed algorithm in overlapping scenarios and introduce a simple remedy. We then discuss the remaining failure cases of Point2RBox++ and potential future directions.

\begin{figure*}[t] 
    \centering
    \includegraphics[width=\textwidth]{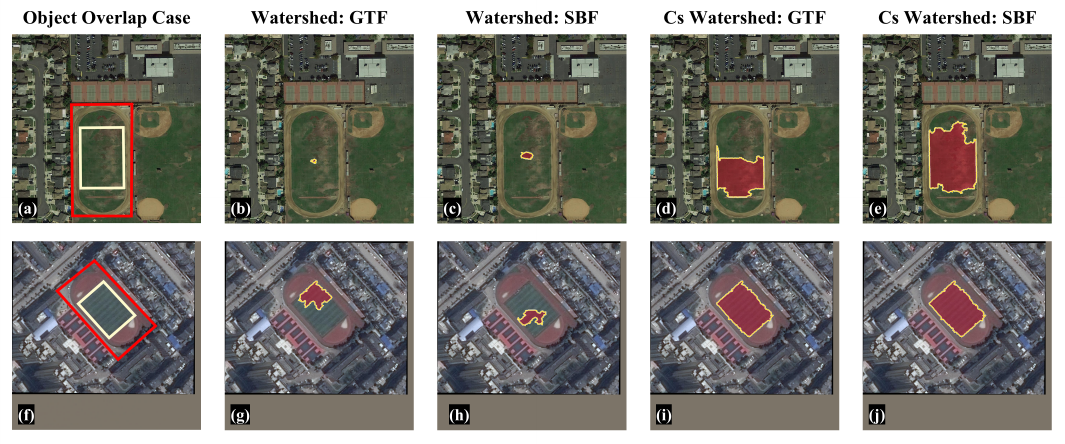} 
    
    \caption{Qualitative comparison of target segmentation under challenging overlap scenarios, contrasting the native Watershed baseline with our class-specific modification. 
    (a), (f) Input images overlaid with ground-truth oriented bounding boxes (OBBs) depicting typical overlapping cases. 
    (b)--(c), (g)--(h) Limitations of the native Watershed algorithm.
    (d)--(e), (i)--(j) Enhanced segmentation results yielded by our proposed class-specific Watershed strategy. By decoupling overlapping semantics into independent, category-specific spaces, our method effectively eliminates the feature-level masking effect, driving substantial mask quality improvements.}
    \label{fig:class_specific_watershed}
    \vspace{-2pt}
\end{figure*}

\subsubsection{Class-specific Watershed for Overlapping Scenarios}\label{subsubsec:class_specific_watershed}
Mask quality is critical for point-supervised learning. As shown in the second and third columns of Fig.~\ref{fig:class_specific_watershed}, the Watershed algorithm suffers from severe degradation when handling overlapping objects. To address this issue, we introduce class-specific Watershed, which constructs Voronoi diagrams and performs Watershed segmentation separately for each object category instead of treating all objects jointly. Taking the ground track field (GTF) and soccer ball field (SBF) categories as examples, the fourth and fifth columns of Fig.~\ref{fig:class_specific_watershed} demonstrate improved mask quality under severe overlaps. This improvement is further validated quantitatively in Table~\ref{tab:dota_results_compliant} (Point2RBox-v2+PLA+CS), where the proposed trick improves overall performance by 1.45 percentage points (56.55\% vs. 58.00\%).




\subsubsection{Limitations of Point2RBox++ and Future Directions}

\begin{figure*}[t] 
    \centering
    \includegraphics[width=\textwidth]{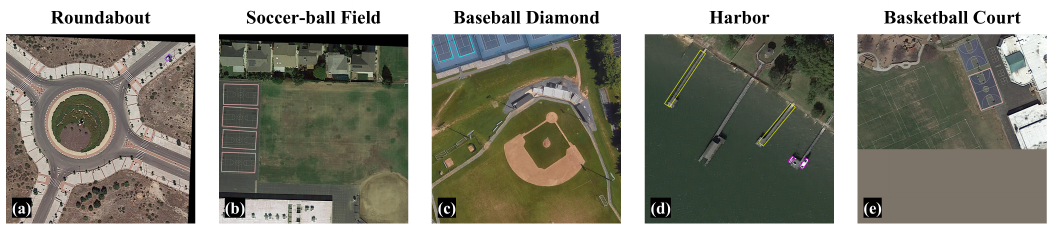} 
    
    \caption{Empirical analysis of representative failure cases and potential future research directions. 
    Although our proposed framework effectively mitigates overlapping and containment ambiguities, counter-intuitive omissions (False Negatives) still persist on certain highly distinct and well-defined objects.}
    \label{fig:badcases}
\end{figure*}

We analyze the remaining failure cases of Point2RBox++ in Fig.~\ref{fig:badcases}. Despite its strong performance, our method still produces false negatives on some well-defined and distinctive targets, indicating potential directions for further improvement.



\section{Conclusion}

This paper presents Point2RBox++, a unified framework for point-supervised oriented object detection, developed through a progressive evolution from Point2RBox-v2 and Point2RBox-v3. By revisiting the challenges of point supervision, we identify three key aspects that limit performance: label assignment, geometric ambiguity, and pseudo-label reliability. 

To address these challenges, we introduce Progressive Label Assignment (PLA), which restores the compatibility between point supervision and FPN-based detectors through dynamically generated pseudo labels. We further propose self-supervised geometric regularization that learns object orientation and scale without explicit annotations by exploiting view consistency, Gaussian overlap constraints, and edge alignment. Moreover, we establish a unified pseudo-label learning paradigm that evolves from layout-based generation to prompt-based segmentation and finally to adaptive pseudo-label selection through the proposed Min-Match Loss. This formulation removes task-specific heuristic rules and provides a flexible mechanism for integrating diverse pseudo-label sources. Extensive experiments on diverse aerial, remote sensing, industrial, and microscopic datasets demonstrate that Point2RBox++ achieves state-of-the-art performance, substantially narrowing the gap between point-supervised and fully supervised oriented object detection. We hope this work inspires further research on efficient annotation strategies and weakly supervised visual perception.

\bibliographystyle{IEEEtran}
\bibliography{TPAMI_PointRBox++}

@inproceedings{zhang2025point2rbox,
  title={Point2RBox-v3: Self-Bootstrapping from Point Annotations via Integrated Pseudo-Label Refinement and Utilization},
  author={Zhang, Teng and Fan, Ziqian and Liu, Mingxin and Zhang, Xin and Lu, Xudong and Li, Wentong and Zhou, Yue and Yu, Yi and Li, Xiang and Yan, Junchi and Yang, Xue},
  booktitle={International Conference on Learning Representations},
  year={2026}
}

@article{yu2025whollywood,
  title={Wholly-WOOD: Wholly Leveraging Diversified-quality Labels for Weakly-supervised Oriented Object Detection}, 
  author={Yi Yu and Xue Yang and Yansheng Li and Zhenjun Han and Feipeng Da and Junchi Yan},
  year={2025},
  journal={IEEE Transactions on Pattern Analysis and Machine Intelligence},
}

@inproceedings{yu2025point2rbox,
  title={Point2rbox-v2: Rethinking point-supervised oriented object detection with spatial layout among instances},
  author={Yu, Yi and Ren, Botao and Zhang, Peiyuan and Liu, Mingxin and Luo, Junwei and Zhang, Shaofeng and Da, Feipeng and Yan, Junchi and Yang, Xue},
  booktitle={IEEE/CVF Conference on Computer Vision and Pattern Recognition},
  pages={19283--19293},
  year={2025}
}

@inproceedings{yu2024point2rbox,
  title={Point2rbox: Combine knowledge from synthetic visual patterns for end-to-end oriented object detection with single point supervision},
  author={Yu, Yi and Yang, Xue and Li, Qingyun and Da, Feipeng and Dai, Jifeng and Qiao, Yu and Yan, Junchi},
  booktitle={IEEE/CVF Conference on Computer Vision and Pattern Recognition},
  pages={16783--16793},
  year={2024}
}

@inproceedings{yu2023h2rboxv2,
  author={Yi Yu and Xue Yang and Qingyun Li and Yue Zhou and Feipeng Da and Junchi Yan},
  title={H2RBox-v2: Incorporating Symmetry for Boosting Horizontal Box Supervised Oriented Object Detection}, 
  booktitle={Conference on Neural Information Processing Systems},
  year={2023},
}

@inproceedings{yang2023h2rbox,
  title={H2RBox: Horizontal Box Annotation is All You Need for Oriented Object Detection},
  author={Yang, Xue and Zhang, Gefan and Li, Wentong and Wang, Xuehui and Zhou, Yue and Yan, Junchi},
  booktitle={International Conference on Learning Representations},
  year={2023}
}

@article{mobile_sam,
  title={Faster Segment Anything: Towards Lightweight SAM for Mobile Applications},
  author={Zhang, Chaoning and Han, Dongshen and Qiao, Yu and Kim, Jung Uk and Bae, Sung-Ho and Lee, Seungkyu and Hong, Choong Seon},
  journal={arXiv preprint arXiv:2306.14289},
  year={2023}
}

@article{zhang2025pointobb,
  title={Pointobb-v3: Expanding performance boundaries of single point-supervised oriented object detection},
  author={Zhang, Peiyuan and Luo, Junwei and Yang, Xue and Yu, Yi and Li, Qingyun and Zhou, Yue and Jia, Xiaosong and Lu, Xudong and Chen, Jingdong and Li, Xiang and others},
  journal={International Journal of Computer Vision},
  pages={1--21},
  year={2025},
  publisher={Springer}
}

@InProceedings{luo2024pointobb,
   title     = {PointOBB: Learning Oriented Object Detection via Single Point Supervision},
   author    = {Luo, Junwei and Yang, Xue and Yu, Yi and Li, Qingyun and Yan, Junchi and Li, Yansheng},
   booktitle = {IEEE/CVF Conference on Computer Vision and Pattern Recognition},
   pages     = {16730-16740},
   year      = {2024}
}

@article{liu2025pointsam,
  title={Pointsam: Pointly-supervised segment anything model for remote sensing images},
  author={Liu, Nanqing and Xu, Xun and Su, Yongyi and Zhang, Haojie and Li, Heng-Chao},
  journal={IEEE Transactions on Geoscience and Remote Sensing},
  year={2025},
  publisher={IEEE}
}

@ARTICLE{zhao2019object,
author={Zhao, Zhong-Qiu and Zheng, Peng and Xu, Shou-Tao and Wu, Xindong},
journal={IEEE Transactions on Neural Networks and Learning Systems}, 
title={Object Detection With Deep Learning: A Review}, 
year={2019},
volume={30},
number={11},
pages={3212-3232},
doi={10.1109/TNNLS.2018.2876865}
}

@article{liu2020deep,
title={Deep learning for generic object detection: A survey},
author={Liu, Li and Ouyang, Wanli and Wang, Xiaogang and Fieguth, Paul and Chen, Jie and Liu, Xinwang and Pietik{\"a}inen, Matti},
journal={International Journal of Computer Vision},
volume={128},
number={2},
pages={261--318},
year={2020},
publisher={Springer}
}

@article{wen2023comprehensive,
title={A comprehensive survey of oriented object detection in remote sensing images},
author={Wen, Long and Cheng, Yu and Fang, Yi and Li, Xinyu},
journal={Expert Systems with Applications},
pages={119960},
year={2023},
publisher={Elsevier}
}

@INPROCEEDINGS{tian2019fcos,
author={Tian, Zhi and Shen, Chunhua and Chen, Hao and He, Tong},
booktitle={IEEE/CVF International Conference on Computer Vision}, 
title={FCOS: Fully Convolutional One-Stage Object Detection}, 
year={2019},
volume={},
number={},
pages={9626-9635},
doi={10.1109/ICCV.2019.00972}}

@InProceedings{ding2018learning,
author = {Ding, Jian and Xue, Nan and Long, Yang and Xia, Gui-Song and Lu, Qikai},
title = {Learning RoI Transformer for Oriented Object Detection in Aerial Images},
booktitle = {IEEE/CVF Conference on Computer Vision and Pattern Recognition},
pages={2849--2858},
year = {2019}
}

@InProceedings{xie2021oriented,
author = {Xie, Xingxing and Cheng, Gong and Wang, Jiabao and Yao, Xiwen and Han, Junwei},
title = {Oriented R-CNN for Object Detection},
booktitle = {IEEE/CVF International Conference on Computer Vision},
//month = {October},
year = {2021},
pages = {3520-3529}
}

@INPROCEEDINGS{han2021redet,
author={Han, Jiaming and Ding, Jian and Xue, Nan and Xia, Gui-Song},
booktitle={IEEE/CVF Conference on Computer Vision and Pattern Recognition}, 
title={ReDet: A Rotation-Equivariant Detector for Aerial Object Detection}, 
year={2021},
volume={},
number={},
pages={2785-2794},
doi={10.1109/CVPR46437.2021.00281}
}

@inproceedings{yang2021r3det,
title={R3Det: Refined Single-Stage Detector with Feature Refinement for Rotating Object},
author={Yang, Xue and Yan, Junchi and Feng, Ziming and He, Tao},
booktitle={AAAI Conference on Artificial Intelligence},
volume={35},
//number={4},
pages={3163--3171},
year={2021}
}

@ARTICLE{han2022align,
author={Han, Jiaming and Ding, Jian and Li, Jie and Xia, Gui-Song},
journal={IEEE Transactions on Geoscience and Remote Sensing}, 
title={Align Deep Features for Oriented Object Detection}, 
year={2022},
volume={60},
number={},
pages={1-11},
doi={10.1109/TGRS.2021.3062048}
}

@INPROCEEDINGS{yang2019scrdet,
author={Yang, Xue and Yang, Jirui and Yan, Junchi and Zhang, Yue and Zhang, Tengfei and Guo, Zhi and Sun, Xian and Fu, Kun},
booktitle={IEEE/CVF International Conference on Computer Vision}, 
title={SCRDet: Towards More Robust Detection for Small, Cluttered and Rotated Objects}, 
year={2019},
volume={},
number={},
pages={8231-8240},
doi={10.1109/ICCV.2019.00832}}

@INPROCEEDINGS{qian2021rsdet,
author={Wen Qian and Xue Yang and Silong Peng and Junchi Yan and Yue Guo},
booktitle={AAAI Conference on Artificial Intelligence}, 
title={Learning Modulated Loss for Rotated Object Detection}, 
year={2021},
volume={35},
//number={3},
pages={2458-2466}}

@inproceedings{yang2020arbitrary,
title={Arbitrary-Oriented Object Detection with Circular Smooth Label},
author={Yang, Xue and Yan, Junchi},
booktitle={European Conference on Computer Vision},
pages={677--694},
year={2020}
}

@INPROCEEDINGS{yang2021dense,
author={Yang, Xue and Hou, Liping and Zhou, Yue and Wang, Wentao and Yan, Junchi},
booktitle={IEEE/CVF Conference on Computer Vision and Pattern Recognition}, 
title={Dense Label Encoding for Boundary Discontinuity Free Rotation Detection}, 
year={2021},
volume={},
number={},
pages={15814-15824},
doi={10.1109/CVPR46437.2021.01556}
}

@inproceedings{yu2023psc,
author = {Yu, Yi and Da, Feipeng},
title = {Phase-Shifting Coder: Predicting Accurate Orientation in Oriented Object Detection},
booktitle = {IEEE/CVF Conference on Computer Vision and Pattern Recognition},
year = {2023},
}

@inproceedings{yang2021rethinking,
title={Rethinking Rotated Object Detection with Gaussian Wasserstein Distance Loss},
author={Yang, Xue and Yan, Junchi and Qi, Ming and Wang, Wentao and Zhang, Xiaopeng and Qi, Tian},
booktitle={38th International Conference on Machine Learning},
year={2021},
volume={139},
number={},
pages={11830-11841},
}

@inproceedings{yang2021learning,
author = {Yang, Xue and Yang, Xiaojiang and Yang, Jirui and Ming, Qi and Wang, Wentao and Tian, Qi and Yan, Junchi},
booktitle = {Conference on Neural Information Processing Systems},
pages = {18381--18394},
title = {Learning High-Precision Bounding Box for Rotated Object Detection via Kullback-Leibler Divergence},
volume = {34},
year = {2021}
}

@article{yang2023detecting,
title={Detecting Rotated Objects as Gaussian Distributions and Its 3-D Generalization},
author={Yang, Xue and Zhang, Gefan and Yang, Xiaojiang and Zhou, Yue and Wang, Wentao and Tang, Jin and He, Tao and Yan, Junchi},
journal={IEEE Transactions on Pattern Analysis and Machine Intelligence},
year={2023},
volume={45},
number={4},
pages={4335-4354},
publisher={IEEE}
}

@inproceedings{yang2023kfiou,
title={The KFIoU Loss for Rotated Object Detection},
author={Xue Yang and Yue Zhou and Gefan Zhang and Jirui Yang and Wentao Wang and Junchi Yan and Xiaopeng Zhang and Qi Tian},
booktitle={International Conference on Learning Representations},
year={2023}
}

@INPROCEEDINGS{yang2019reppoints,
author={Yang, Ze and Liu, Shaohui and Hu, Han and Wang, Liwei and Lin, Stephen},
booktitle={IEEE/CVF International Conference on Computer Vision}, 
title={RepPoints: Point Set Representation for Object Detection}, 
year={2019},
volume={},
number={},
pages={9656-9665},
doi={10.1109/ICCV.2019.00975}}

@article{hou2022grep,
  title={G-rep: Gaussian representation for arbitrary-oriented object detection},
  author={Hou, Liping and Lu, Ke and Yang, Xue and Li, Yuqiu and Xue, Jian},
  journal={Remote Sensing},
  volume={15},
  number={3},
  pages={757},
  year={2023},
  publisher={MDPI}
}

@inproceedings{li2022oriented,
title={Oriented reppoints for aerial object detection},
author={Li, Wentong and Chen, Yijie and Hu, Kaixuan and Zhu, Jianke},
booktitle={IEEE/CVF Conference on Computer Vision and Pattern Recognition},
pages={1829--1838},
year={2022}
}

@article{cao2023p2rbox,
  title={P2rbox: Point prompt oriented object detection with SAM},
  author={Cao, Guangming and Yu, Xuehui and Yu, Wenwen and Han, Xumeng and Yang, Xue and Li, Guorong and Jiao, Jianbin and Han, Zhenjun},
  journal={arXiv preprint arXiv:2311.13128},
  year={2023}
}

@article{iqbal2021leveraging,
title = {Leveraging orientation for weakly supervised object detection with application to firearm localization},
journal = {Neurocomputing},
volume = {440},
pages = {310-320},
year = {2021},
issn = {0925-2312},
doi = {https://doi.org/10.1016/j.neucom.2021.01.075},
author = {Javed Iqbal and Muhammad Akhtar Munir and Arif Mahmood and Afsheen Rafaqat Ali and Mohsen Ali},
}

@inproceedings{sun2021oriented,
title={Oriented Object Detection For Remote Sensing Images Based On Weakly Supervised Learning},
author={Sun, Yongqing and Ran, Jie and Yang, Feng and Gao, Chenqiang and Kurozumi, Takayuki and Kimata, Hideaki and Ye, Ziqi},
booktitle={IEEE International Conference on Multimedia \& Expo Workshops},
pages={1--6},
year={2021},
}

@Inproceedings{zhu2023knowledge,
author = {Tianyu Zhu and Bryce Ferenczi and Pulak Purkait and Tom Drummond and Hamid Rezatofighi and Anton van den Hengel},
title = {Knowledge combination to learn rotated detection without rotated annotation},
booktitle = {IEEE/CVF Conference on Computer Vision and Pattern Recognition},
year = {2023},
}

@INPROCEEDINGS{chen2022pointtobox,
title={Point-to-Box Network for Accurate Object Detection via Single Point Supervision}, 
author={Pengfei Chen and Xuehui Yu and Xumeng Han and Najmul Hassan and Kai Wang and Jiachen Li and Jian Zhao and Humphrey Shi and Zhenjun Han and Qixiang Ye},
year={2022},
booktitle={European Conference on Computer Vision},
}

@INPROCEEDINGS{gao2022weakly,
title={Weakly-Supervised Salient Object Detection Using Point Supervision}, 
author={Shuyong Gao and Wei Zhang and Yan Wang and Qianyu Guo and Chenglong Zhang and Yangji He and Wenqiang Zhang},
year={2022},
booktitle={AAAI Conference on Artificial Intelligence},
volume={36},
pages={670-678}
}

@inproceedings{li2023point2mask,
title={Point2Mask: Point-supervised Panoptic Segmentation via Optimal Transport},
author={Wentong Li and Yuqian Yuan and Song Wang and Jianke Zhu and Jianshu Li and Jian Liu and Lei Zhang},
booktitle={IEEE/CVF International Conference on Computer Vision},
year={2023}
}

@article{wang2024explicit,
  title={Explicit and Implicit Box Equivariance Learning for Weakly-Supervised Rotated Object Detection},
  author={Wang, Linfei and Zhan, Yibing and Lin, Xu and Yu, Baosheng and Ding, Liang and Zhu, Jianqing and Tao, Dapeng},
  journal={IEEE Transactions on Emerging Topics in Computational Intelligence},
  year={2024},
  publisher={IEEE}
}

@article{zhang2024pmho,
  title={PMHO: Point-supervised Oriented Object Detection Based on Segmentation-Driven Proposal Generation},
  author={Zhang, Shun and Long, Jihui and Xu, Yaohui and Mei, Shaohui},
  journal={IEEE Transactions on Geoscience and Remote Sensing},
  year={2024},
  publisher={IEEE}
}

@inproceedings{kirillov2023segment,
  title={Segment anything},
  author={Kirillov, Alexander and Mintun, Eric and Ravi, Nikhila and Mao, Hanzi and Rolland, Chloe and Gustafson, Laura and Xiao, Tete and Whitehead, Spencer and Berg, Alexander C and Lo, Wan-Yen and others},
  booktitle={IEEE/CVF International Conference on Computer Vision},
  pages={4015--4026},
  year={2023}
}

@inproceedings{xia2018dota,
title={DOTA: A large-scale dataset for object detection in aerial images},
author={Xia, Gui-Song and Bai, Xiang and Ding, Jian and Zhu, Zhen and Belongie, Serge and Luo, Jiebo and Datcu, Mihai and Pelillo, Marcello and Zhang, Liangpei},
booktitle={IEEE Conference on Computer Vision and Pattern Recognition},
pages={3974--3983},
year={2018}
}

@inproceedings{zhou2022mmrotate,
  title={Mmrotate: A rotated object detection benchmark using pytorch},
  author={Zhou, Yue and Yang, Xue and Zhang, Gefan and Wang, Jiabao and Liu, Yanyi and Hou, Liping and Jiang, Xue and Liu, Xingzhao and Yan, Junchi and Lyu, Chengqi and others},
  booktitle={ACM International Conference on Multimedia},
  pages={7331--7334},
  year={2022}
}

@article{yang2018automatic,
  title={Automatic ship detection in remote sensing images from google earth of complex scenes based on multiscale rotation dense feature pyramid networks},
  author={Yang, Xue and Sun, Hao and Fu, Kun and Yang, Jirui and Sun, Xian and Yan, Menglong and Guo, Zhi},
  journal={Remote Sensing},
  volume={10},
  number={1},
  pages={132},
  year={2018},
  publisher={Multidisciplinary Digital Publishing Institute}
}

@article{yang2022scrdet++,
  title={Scrdet++: Detecting small, cluttered and rotated objects via instance-level feature denoising and rotation loss smoothing},
  author={Yang, Xue and Yan, Junchi and Liao, Wenlong and Yang, Xiaokang and Tang, Jin and He, Tao},
  journal={IEEE Transactions on Pattern Analysis and Machine Intelligence},
  volume={45},
  number={2},
  pages={2384--2399},
  year={2022},
  publisher={IEEE}
}

@article{yang2022arbitrary,
  title={On the arbitrary-oriented object detection: Classification based approaches revisited},
  author={Yang, Xue and Yan, Junchi},
  journal={International Journal of Computer Vision},
  volume={130},
  number={5},
  pages={1340--1365},
  year={2022},
  publisher={Springer}
}

@article{murrugarra2024probabilistic,
  title={Probabilistic Intersection-Over-Union for Training and Evaluation of Oriented Object Detectors},
  author={Murrugarra-Llerena, Jeffri and Kirsten, Lucas N and Zeni, Luis Felipe and Jung, Claudio R},
  journal={IEEE Transactions on Image Processing},
  year={2024},
  publisher={IEEE}
}

@inproceedings{he2016deep,
title={Deep residual learning for image recognition},
author={He, Kaiming and Zhang, Xiangyu and Ren, Shaoqing and Sun, Jian},
booktitle={IEEE Conference on Computer Vision and Pattern Recognition},
pages={770--778},
year={2016}
}

@inproceedings{lin2017feature,
  title={Feature pyramid networks for object detection},
  author={Lin, Tsung-Yi and Doll{\'a}r, Piotr and Girshick, Ross and He, Kaiming and Hariharan, Bharath and Belongie, Serge},
  booktitle={IEEE Conference on Computer Vision and Pattern Recognition},
  pages={2117--2125},
  year={2017}
}

@article{fu2020rotation,
title = {Rotation-aware and multi-scale convolutional neural network for object detection in remote sensing images},
journal = {ISPRS Journal of Photogrammetry and Remote Sensing},
volume = {161},
pages = {294-308},
year = {2020},
issn = {0924-2716},
doi = {https://doi.org/10.1016/j.isprsjprs.2020.01.025},
author = {Kun Fu and Zhonghan Chang and Yue Zhang and Guangluan Xu and Keshu Zhang and Xian Sun},
}

@ARTICLE{feng2021deep,
author={Feng, Di and Haase-Schütz, Christian and Rosenbaum, Lars and Hertlein, Heinz and Gläser, Claudius and Timm, Fabian and Wiesbeck, Werner and Dietmayer, Klaus},
journal={IEEE Transactions on Intelligent Transportation Systems}, 
title={Deep Multi-Modal Object Detection and Semantic Segmentation for Autonomous Driving: Datasets, Methods, and Challenges}, 
year={2021},
volume={22},
number={3},
pages={1341-1360},
doi={10.1109/TITS.2020.2972974}
}

@INPROCEEDINGS{liao2018rotation,
author={Liao, Minghui and Zhu, Zhen and Shi, Baoguang and Xia, Gui-Song and Bai, Xiang},
booktitle={IEEE/CVF Conference on Computer Vision and Pattern Recognition}, 
title={Rotation-Sensitive Regression for Oriented Scene Text Detection}, 
year={2018},
volume={},
number={},
pages={5909-5918},
doi={10.1109/CVPR.2018.00619}
}

@INPROCEEDINGS{liu2018fots,
author={Liu, Xuebo and Liang, Ding and Yan, Shi and Chen, Dagui and Qiao, Yu and Yan, Junjie},
booktitle={IEEE/CVF Conference on Computer Vision and Pattern Recognition}, 
title={FOTS: Fast Oriented Text Spotting with a Unified Network}, 
year={2018},
volume={},
number={},
pages={5676-5685},
doi={10.1109/CVPR.2018.00595}
}

@INPROCEEDINGS{zhou2017east,
author={Zhou, Xinyu and Yao, Cong and Wen, He and Wang, Yuzhi and Zhou, Shuchang and He, Weiran and Liang, Jiajun},
booktitle={IEEE Conference on Computer Vision and Pattern Recognition}, 
title={EAST: An Efficient and Accurate Scene Text Detector}, 
year={2017},
volume={},
number={},
pages={2642-2651},
doi={10.1109/CVPR.2017.283}
}

@inproceedings{goldman2019precise,
title={Precise detection in densely packed scenes},
author={Goldman, Eran and Herzig, Roei and Eisenschtat, Aviv and Goldberger, Jacob and Hassner, Tal},
booktitle={IEEE/CVF Conference on Computer Vision and Pattern Recognition},
pages={5227--5236},
year={2019}
}

@inproceedings{pan2020dynamic,
title={Dynamic Refinement Network for Oriented and Densely Packed Object Detection},
author={Pan, Xingjia and Ren, Yuqiang and Sheng, Kekai and Dong, Weiming and Yuan, Haolei and Guo, Xiaowei and Ma, Chongyang and Xu, Changsheng},
booktitle={IEEE/CVF Conference on Computer Vision and Pattern Recognition},
pages={11207--11216},
year={2020}
}

@article{li2020object,
title={Object detection in optical remote sensing images: A survey and a new benchmark},
author={Li, Ke and Wan, Gang and Cheng, Gong and Meng, Liqiu and Han, Junwei},
journal={ISPRS Journal of Photogrammetry and Remote Sensing},
volume={159},
pages={296--307},
year={2020}
}

@article{cheng2022anchor,
title={Anchor-free oriented proposal generator for object detection},
author={Cheng, Gong and Wang, Jiabao and Li, Ke and Xie, Xingxing and Lang, Chunbo and Yao, Yanqing and Han, Junwei},
journal={IEEE Transactions on Geoscience and Remote Sensing},
year={2022},
publisher={IEEE}
}

@inproceedings{ren2024pointobbv2,
title={PointOBB-v2: Towards Simpler, Faster, and Stronger Single Point Supervised Oriented Object Detection}, 
author={Botao Ren and Xue Yang and Yi Yu and Junwei Luo and Zhidong Deng},
year={2025},
booktitle={International Conference on Learning Representations},
}

@inproceedings{paszke2019pytorch,
author = {Paszke, Adam and Gross, Sam and Massa, Francisco and Lerer, Adam and Bradbury, James and Chanan, Gregory and Killeen, Trevor and Lin, Zeming and Gimelshein, Natalia and Antiga, Luca and Desmaison, Alban and Kopf, Andreas and Yang, Edward and DeVito, Zachary and Raison, Martin and Tejani, Alykhan and Chilamkurthy, Sasank and Steiner, Benoit and Fang, Lu and Bai, Junjie and Chintala, Soumith},
booktitle = {Conference on Neural Information Processing Systems},
//editor = {H. Wallach and H. Larochelle and A. Beygelzimer and F. d\textquotesingle Alch\'{e}-Buc and E. Fox and R. Garnett},
pages = {8024--8035},
//publisher = {Curran Associates, Inc.},
title = {PyTorch: An Imperative Style, High-Performance Deep Learning Library},
//url = {https://proceedings.neurips.cc/paper/2019/file/bdbca288fee7f92f2bfa9f7012727740-Paper.pdf},
volume = {32},
year = {2019}
}

@article{aurenhammer1991voronoi,
author = {Aurenhammer, Franz},
title = {Voronoi diagrams—a survey of a fundamental geometric data structure},
year = {1991},
issue_date = {Sept. 1991},
publisher = {Association for Computing Machinery},
address = {New York, NY, USA},
volume = {23},
number = {3},
issn = {0360-0300},
//url = {https://doi.org/10.1145/116873.116880},
//doi = {10.1145/116873.116880},
journal = {ACM Computing Surveys},
month = sep,
pages = {345–405},
numpages = {61},
}

@ARTICLE{vincent1991watersheds,
author={Vincent, L. and Soille, P.},
journal={IEEE Transactions on Pattern Analysis and Machine Intelligence}, 
title={Watersheds in digital spaces: an efficient algorithm based on immersion simulations}, 
year={1991},
volume={13},
number={6},
pages={583-598},
doi={10.1109/34.87344}
}

@inproceedings{loshchilov2018decoupled,
title={Decoupled Weight Decay Regularization},
author={Loshchilov, Ilya and Hutter, Frank},
booktitle={International Conference on Learning Representations},
year={2018}
}

@InProceedings{he2017maskrcnn,
author = {He, Kaiming and Gkioxari, Georgia and Dollar, Piotr and Girshick, Ross},
title = {Mask R-CNN},
booktitle = {IEEE International Conference on Computer Vision},
month = {Oct},
year = {2017}
}

@inproceedings{tian2021boxinst,
title={Boxinst: High-performance instance segmentation with box annotations},
author={Tian, Zhi and Shen, Chunhua and Wang, Xinlong and Chen, Hao},
booktitle={IEEE/CVF Conference on Computer Vision and Pattern Recognition},
pages={5443--5452},
year={2021}
}

@article{li2025star,
  title={STAR: A First-Ever Dataset and a Large-Scale Benchmark for Scene Graph Generation in Large-Size Satellite Imagery.},
  author={Li, Yansheng and Wang, Linlin and Wang, Tingzhu and Yang, Xue and Luo, Junwei and Wang, Qi and Deng, Youming and Wang, Wenbin and Sun, Xian and Li, Haifeng and others},
  journal={IEEE Trans. Pattern Anal. Mach. Intell.},
  volume={47},
  number={3},
  pages={1832--1849},
  year={2025}
}

@ARTICLE{yu2024boundary,
  author = {Yu, Yi and Da, Feipeng},
  journal={IEEE Transactions on Pattern Analysis and Machine Intelligence}, 
  title={On Boundary Discontinuity in Angle Regression Based Arbitrary Oriented Object Detection}, 
  year={2024},
  volume={46},
  number={10},
  pages={6494-6508},
  doi={10.1109/TPAMI.2024.3378777}
}

@InProceedings{soria2023teed,
author    = {Soria, Xavier and Li, Yachuan and Rouhani, Mohammad and Sappa, Angel D.},
title     = {Tiny and Efficient Model for the Edge Detection Generalization},
booktitle = {IEEE/CVF International Conference on Computer Vision Workshops},
month     = {October},
year      = {2023},
pages     = {1364-1373}
}

@article{lu2024afws,
  title={AFWS: Angle-Free Weakly-Supervised Rotating Object Detection for Remote Sensing Images},
  author={Lu, Junyan and Hu, Qinglei and Zhu, Ruifei and Wei, Yali and Li, Tie},
  journal={IEEE Transactions on Geoscience and Remote Sensing},
  year={2024},
  publisher={IEEE}
}

@article{zhang2025rsar,
  title={Rsar: Restricted State Angle Resolver and Rotated SAR Benchmark},
  author={Zhang, Xin and Yang, Xue and Li, Yuxuan and Yang, Jian and Cheng, Ming-Ming and Li, Xiang},
  journal={arXiv preprint arXiv:2501.04440},
  year={2025}
}

@article{li2025simple,
  title={A simple aerial detection baseline of multimodal language models},
  author={Li, Qingyun and Chen, Yushi and Shu, Xinya and Chen, Dong and He, Xin and Yu, Yi and Yang, Xue},
  journal={arXiv preprint arXiv:2501.09720},
  year={2025}
}

@inproceedings{liu2026pwood,
  author = {Liu, Mingxin and Zhang, Peiyuan and Liu, Yuan and Zhang, Wei and Zhou, Yue and Liao, Ning and Gong, Ziyang and Luo, Junwei and Wang, Zhirui and Yu, Yi and Yang, Xue},
  title = {Partial Weakly-Supervised Oriented Object Detection},
  booktitle = {IEEE/CVF Conference on Computer Vision and Pattern Recognition},
  month = {June},
  year = {2026},
  pages = {27644-27654}
}

@inproceedings{lin2017focal,
  title={Focal loss for dense object detection},
  author={Lin, Tsung-Yi and Goyal, Priya and Girshick, Ross and He, Kaiming and Doll{\'a}r, Piotr},
  booktitle={IEEE International Conference on Computer Vision},
  pages={2980--2988},
  year={2017}
}

@article{lu2025semantic,
  title={Semantic Segmentation Everything Model for Point-Prompted Oriented Object Detection},
  author={Lu, Xuran and Bie, Zhisong},
  journal={Electronics Letters},
  volume={61},
  number={1},
  pages={e70254},
  year={2025},
  publisher={Wiley Online Library}
}

@inproceedings{yu2026lv,
  title={Automatic LV Localization and Short-Axis Plane Estimation from Arbitrary CMR Slice},
  author={Yi Yu and Yixuan Liu and Ziyu Zhang and Parker Martin and Zhenyu Bu and Yuchi Han and Yuan Xue},
  booktitle={International Conference on Medical Image Computing and Computer Assisted Intervention},
  year={2026}
}

@article{li2025pcbssd,
title = {PCBSSD: Self-supervised symmetry-aware detector for PCB displacement and orientation inspection},
journal = {Measurement},
volume = {243},
pages = {116342},
year = {2025},
issn = {0263-2241},
doi = {https://doi.org/10.1016/j.measurement.2024.116342},
author = {Jingxuan Li and Feipeng Da and Yi Yu},
}

@Article{li2026rscovlm,
AUTHOR = {Li, Qingyun and Ma, Shuran and Luo, Junwei and Yu, Yi and Zhou, Yue and Wang, Fengxiang and Lu, Xudong and Wang, Xiaoxing and He, Xin and Chen, Yushi and Yang, Xue},
TITLE = {Co-Training Vision-Language Models for Remote Sensing Multi-Task Learning},
JOURNAL = {Remote Sensing},
VOLUME = {18},
YEAR = {2026},
NUMBER = {2},
ARTICLE-NUMBER = {222},
//URL = {https://www.mdpi.com/2072-4292/18/2/222},
ISSN = {2072-4292},
DOI = {10.3390/rs18020222}
}

\clearpage

\section*{Supplementary}\label{supp}
In this supplementary material, we provide additional details to complement the main paper, including: \textbf{1)} additional qualitative comparisons between our Point2RBox series and prior arts; \textbf{2)} the detailed computation of the five indicators used in the prior-guided dynamic mask (PGDM) strategy; \textbf{3)} visualization of failure cases where both Watershed and SAM produce unsatisfactory results; and \textbf{4)} a comprehensive summary of the key notations used throughout this paper.

\subsection{Additional Qualitative Comparisons}\label{supp_qualitative_res}

\begin{figure*}[b]
    \centering
    \includegraphics[width=\textwidth]{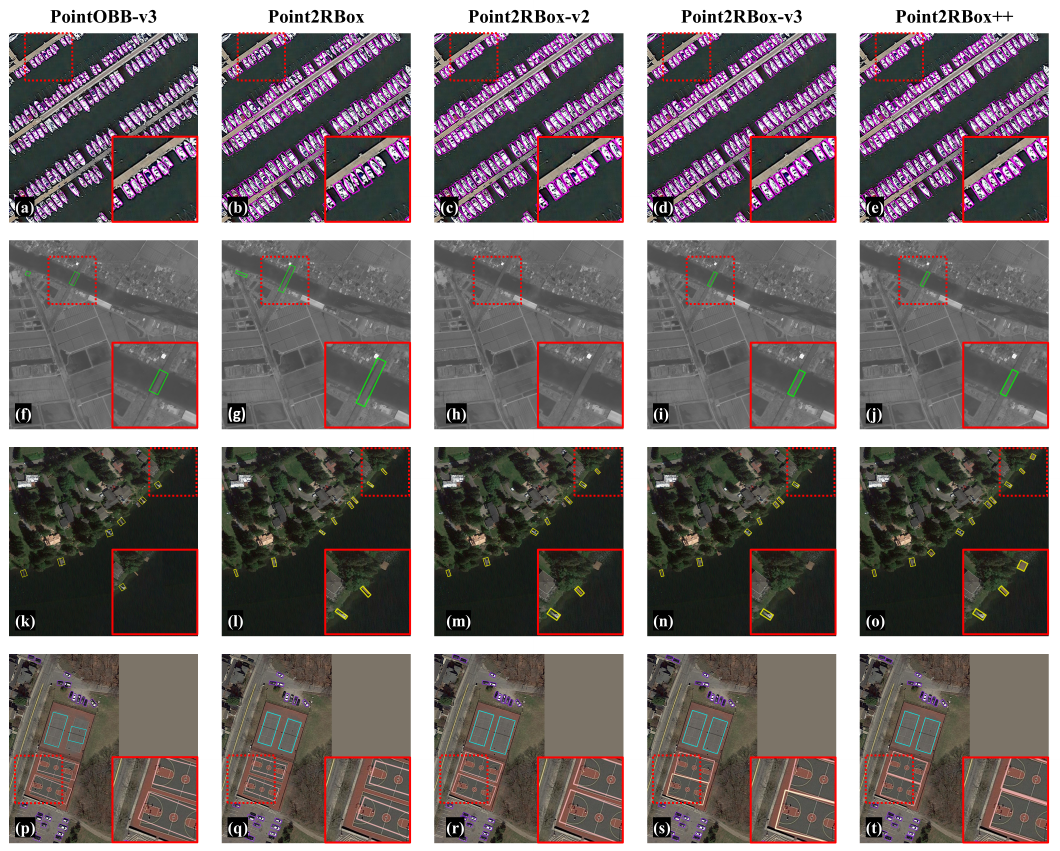} 

    \caption{Qualitative comparison of different point-supervised object detection methods. The evaluation is conducted across two distinct dimensions. (a)-(e) Superiority over existing methods: Compared with contemporary methods like PointOBB-v3~\cite{zhang2025pointobb} and Point2RBox~\cite{yu2024point2rbox}, which suffer from inaccurate localization and missed detections, our proposed series (Point2RBox-v2~\cite{yu2025point2rbox}, Point2RBox-v3~\cite{zhang2025point2rbox}, and Point2RBox++) consistently achieve tighter and more precise bounding boxes. (f)-(t) Internal comparison among our proposed variants: Specifically, (f)-(j) demonstrate the advantages of Point2RBox-v3 and Point2RBox++ in complex bridge scenarios, while (k)-(t) highlight the superior capability of our top-performing model, Point2RBox++, in handling highly challenging harbor and basketball-court environments.}

    \label{fig:vis}
\end{figure*}
\begin{figure*}[!t]
    \centering
    \includegraphics[width=\textwidth]{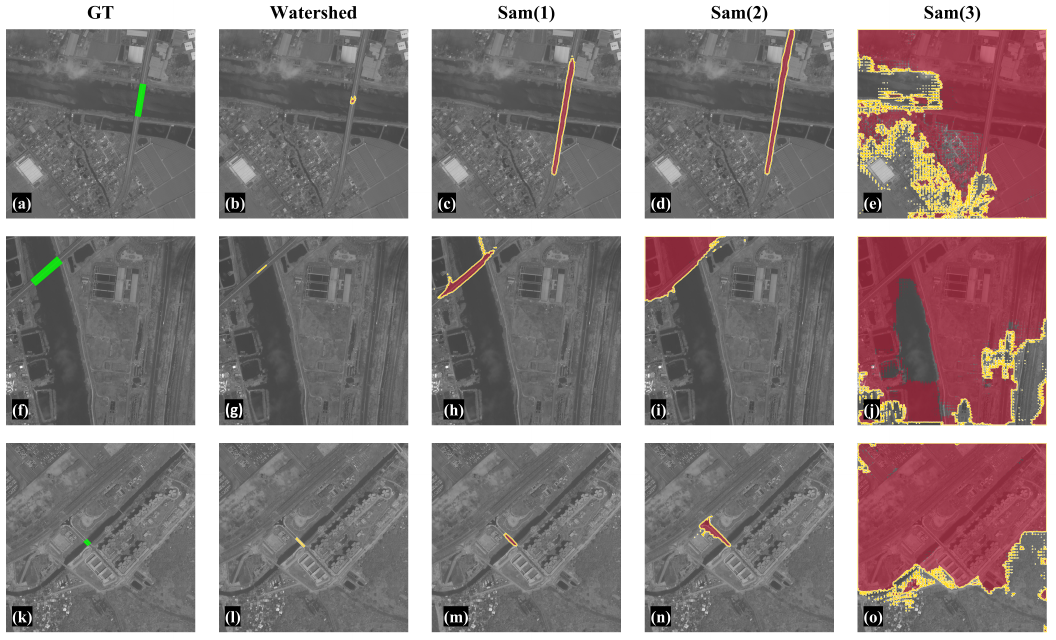}
    \caption{Qualitative comparison of mask predictions on challenging samples. Columns (a), (f), and (k) denote the ground truth masks for three representative examples. Columns (b), (g), and (l) show the segmentation results produced by the watershed method. Columns (c)-(e), (h)-(j), and (m)-(o) present the three candidate masks generated by SAM for each corresponding example, respectively. It can be observed that both watershed and SAM suffer from evident deficiencies, particularly over-segmentation, where the predicted masks tend to erroneously extend to the surrounding background regions, failing to precisely delineate the target boundaries.}
    \label{fig:mask_failed_cases}
\end{figure*}

To qualitatively evaluate the effectiveness of our proposed methods, we present comprehensive visual comparisons in Fig.~\ref{fig:vis}. The comparison is conducted across two distinct dimensions.

First, we compare our Point2RBox series against contemporary point-supervised methods, including PointOBB-v3~\cite{zhang2025pointobb} and Point2RBox~\cite{yu2024point2rbox}. As shown in Fig.~\ref{fig:vis} (a)-(e), prior methods suffer from inaccurate localization and missed detections, whereas our proposed approaches ( Point2RBox-v2~\cite{yu2025point2rbox}, Point2RBox-v3~\cite{zhang2025point2rbox}, and Point2RBox++) consistently produce tighter and more precise bounding boxes.

Second, we conduct an internal comparison among our own variants. As illustrated in Fig.~\ref{fig:vis} (f)-(j), both Point2RBox-v3 and Point2RBox++ demonstrate clear advantages in complex bridge scenarios, delivering more robust detections under challenging structural layouts. Furthermore, Fig.~\ref{fig:vis} (k)-(t) highlight the superior capability of our top-performing model, Point2RBox++, in handling highly challenging harbor and basketball-court environments, where it achieves accurate localization.

\subsection{Failure Cases of Both Watershed and SAM}\label{supp_mask_failed}

Based on Table~\ref{tab:ana_pseudo_label_quality}, both SAM and watershed-based masks exhibit significant defects in the bridge category. In Fig.~\ref{fig:mask_failed_cases}, we quantitatively present three representative examples. Specifically, SAM-based masks tend to suffer from over-segmentation, where the predicted regions often extend to the road surfaces connected at both ends of the bridge. In contrast, watershed-based masks are prone to under-segmentation, failing to fully capture the complete spatial extent of the bridge structures. Therefore, for such cases, visual information alone is insufficient to alleviate this problem, and more advanced segmentation methods incorporating semantic information may be required. This remains a promising direction for future research.

\subsection{Detailed Computation of the Five PGDM Indicators}\label{supp_detailed_pgdm}

\begin{table*}[ht]
\centering
\caption{Summary of Key Notations.}
\label{tab:notation}
\begin{tabular}{c|l|c}
\hline
\textbf{Notation} & \textbf{Description} & \textbf{Defined in} \\
\hline
$I$ & Input image & Sec.Sec.~\ref{sec:methodology} \\
$P = \{(x_i, y_i)\}_{i=1}^{N}$ & Set of point annotations for all instances in the image & Sec.~\ref{sec:methodology} \\
$(x_{c}, y_{c}, w, h, \theta)$ & Rotated bounding box (RBox) parameters: center coordinates, width, height, and orientation angle & Sec.~\ref{sec:methodology} \\
$cls$ & Instance category label & Sec.~\ref{sec:methodology} \\
$\mathcal{N}(\mu, \Sigma)$ & 2D Gaussian distribution representing an oriented object & Sec.~\ref{sec:methodology} \\
$N$ & Number of object instances in the image & Sec.~\ref{sec:methodology} \\
$PL_{i}$ & Pseudo label generated for the $i$-th ground truth point & Sec.~\ref{subsubsec:pla} \\
$C_{i}$ & Set of candidate prediction boxes for point $i$ & Sec.~\ref{subsubsec:pla} \\
$\operatorname{score}(\cdot)$ & Raw classification confidence output by the detection network & Sec.~\ref{subsubsec:pla} \\
$I_\mathrm{aug}$ & Augmented view of input image $I$ & Sec.~\ref{subsubsec:view_consistency} \\
$\alpha$ & Image augmentation transformation matrix & Sec.~\ref{subsubsec:view_consistency} \\
$\Sigma_{\mathrm{aug}}$ & Covariance matrix of augmented view & Sec.~\ref{subsubsec:view_consistency} \\
$\theta_{\mathrm{aug}}$ & Orientation angle of augmented view & Sec.~\ref{subsubsec:view_consistency} \\
$\mathcal{L}_\mathrm{ss}$ & Self-supervised consistency loss & Sec.~\ref{subsubsec:view_consistency} \\
$L_\mathrm{GWD}(\cdot)$ & Gaussian Wasserstein Distance loss & Sec.~\ref{subsubsec:view_consistency} \\
$L_\mathrm{ANG}(\cdot)$ & Angle loss function with periodicity handling & Sec.~\ref{subsubsec:view_consistency} \\
$\mathcal{L}_\mathrm{O}(\cdot)$ & Gaussian overlap loss & Sec.~\ref{subsubsec:gaussian_overlap_loss} \\
$\mathbf{U}$ & Local region extracted by Rotated RoI Align, $\mathbf{U} \in \mathbb{R}^{(2K+1) \times (2K+1)}$ & Sec.~\ref{subsubsec:edge_loss} \\
$K$ & Parameter controlling the size of the extracted region ($K=24$) & Sec.~\ref{subsubsec:edge_loss} \\
$\beta$ & Expansion factor for the RBox region ($\beta=1.6$) & Sec.~\ref{subsubsec:edge_loss} \\
$h_t$ & Regression target for height & Sec.~\ref{subsubsec:edge_loss} \\
$w_t$ & Regression target for width & Sec.~\ref{subsubsec:edge_loss} \\
$\mathcal{L}_E$ & Edge loss & Sec.~\ref{subsubsec:edge_loss} \\
$\mathbf{M}_{\mathrm{Watershed}}$ & Mask produced by watershed & Sec.~\ref{subsubsec:voronoi_watershed} \\
$H$ & Height of the input image in pixels & Sec.~\ref{subsubsec:ppfm} \\
$W$ & Width of the input image in pixels & Sec.~\ref{subsubsec:ppfm} \\
$\mathcal{P}$ & SAM point prompt set, $\mathcal{P} = \{(\mathbf{p}_i, l_i)\}_{i=1}^N$, extended from $P$ with binary labels & Sec.~\ref{subsubsec:ppfm} \\
$\mathbf{p}_i$ & 2D pixel coordinates of the $i$-th point prompt & Sec.~\ref{subsubsec:ppfm} \\
$l_i$ & Binary label of the $i$-th point prompt ($1$ for foreground, $0$ for background) & Sec.~\ref{subsubsec:ppfm} \\
$\mathbf{M}_\mathrm{SAM}$ & Predicted binary masks output by SAM, $\mathbf{M}_{\mathrm{SAM}}\in\{0,1\}^{N\times3\times H\times W}$ & Sec.~\ref{subsubsec:ppfm} \\
$\mathbf{S}$ & Confidence scores for each mask candidate, $\mathbf{S}\in[0,1]^{N\times 3}$ & Sec.~\ref{subsubsec:ppfm} \\
$\mathbf{M}$ & Generic notation for pseudo mask labels & Sec.~\ref{subsubsec:voronoi_watershed_loss} \\
$\mathcal{L}_W$ & Width and height regression loss & Sec.~\ref{subsubsec:voronoi_watershed_loss} \\
$\mathcal{L}_{\mathrm{PGDM}}$ & Prior Guided Dynamic Mask loss & Sec.~\ref{subsubsec:multi-pseudo-prior} \\
$N_\mathrm{thr}$ & Threshold on the number of instances to distinguish between sparse and dense scenes & Sec.~\ref{subsubsec:multi-pseudo-prior} \\

$\mathcal{C}$ & Unified candidate set aggregating pseudo-label masks from multiple sources & Sec.~\ref{subsubsec:multi-pseudo-min-match} \\
$\mathcal{L}_{\text{mm}}$ & Min-Match Loss & Sec.~\ref{subsubsec:multi-pseudo-min-match} \\
\hline
\end{tabular}
\end{table*}

\subsubsection{Center alignment} This metric first checks if the prompt point is inside the mask's minimum area bounding rectangle. If not, the mask is heavily penalized. If it is inside, the score $S_{align}$ is calculated based on the distance $d$ between the prompt point and the center of the rectangle using a Gaussian function.
\begin{equation}
  S_{align} = \exp\left (-\frac{d^2}{2\sigma_c^2}\right),
\end{equation}
where $\sigma_c$ is a scaling factor proportional to the diagonal of the image, ensuring that a smaller distance yields a higher score.
\subsubsection{Color consistency} This metric evaluates color uniformity by calculating the weighted standard deviation of pixel values within the mask, giving higher weight to pixels near the prompt point. The final score $S_{color}$ is mapped from the average weighted standard deviation $\bar{\sigma}_w$ using an exponential decay function:
\begin{equation}
  S_{color} = \exp\left (-\frac{\bar{\sigma}_w}{\lambda}\right).
\end{equation}
where $\lambda$ is an empirical scaling constant. A lower deviation (more uniform color) results in a score closer to 1.
\subsubsection{Rectangularity and Circularity} These metrics quantify how closely the mask's shape resembles a rectangle or a circle. They are defined by the following ratios:
\begin{equation}
 S_{rect} = \frac{A_{mask}}{A_{mabr}}, S_{circ} = \frac{A_{mask}}{A_{mcc}},
\end{equation}
where $A_{mask}$ is the mask area, while $A_{mabr}$ and $A_{mcc}$ are the areas of the minimum area bounding rectangle and the minimum circumscribed circle, respectively. To handle shapes near the edge of the image, the areas $A_{mabr}$ and $A_{mcc}$ are calculated from the parts of the shapes that lie within the image boundaries, that is, the part beyond the image boundaries is cropped and discarded.
\subsubsection{Aspect ratio reliability} This metric checks if the aspect ratio of the mask's minimum area bounding rectangle, $AR = \frac{\max (w, h)}{\min (w, h)}$, is within a predefined range $[R_{min}, R_{max}]$. If $AR$ is within this range, the score is 1. If it falls outside, the score $S_{ar}$ is calculated based on its deviation $D$ from the range:
\begin{equation}
  S_{ar} = \exp (-k \cdot D),
\end{equation}
where $k$ is a decay coefficient and the deviation $D$ is defined as $ (R_{min}/AR - 1)$ if $AR < R_{min}$ or $ (AR/R_{max} - 1)$ if $AR > R_{max}$.
We found that for all non-extremely long-to-wide ratio categories in the remote sensing field, their long-to-wide ratio ranges were within the interval [1, 5], while the predicted incorrect masks were generally outside this range. For example, the fuselage of a plane (excluding the wings). Therefore, in order to enhance the usability of the model, we always set $[R_{min}, R_{max}]$ to be [1, 5].

For each instance \(i\) assigned to the SAM branch, denoted by class \(cls_i\), SAM produces a set of candidate masks $\mathbf{M}_i = \{m_j\}_{j=1}^{3}$. To obtain the optimal mask \(m_i^*\), we adopt a prior-guided class-aware selection strategy, formalized as:
\begin{equation} \label{eq:scoring_function}
m_i^* = \underset{m \in \mathbf{M}_i}{\arg\max} \, \sum_{t=1}^{T} w_{t, cls_i} \cdot \phi_t(m),
\end{equation}
where \(\phi_t(\cdot)\) evaluates the \(t\)-th geometric or appearance property of a given mask, and \(w_{t, cls_i}\) is a class-dependent weight encoding simple prior knowledge, and $T=5$ is the total number of properties.

\subsection{Notation Table}
For clarity and convenience, we summarize the major notations used throughout this paper in Table~\ref{tab:notation}. This table only includes the key symbols that appear across multiple sections or are essential for understanding the overall framework. Section-specific variables, intermediate representations, and implementation-related details are defined locally when they are first introduced.

\end{document}